\documentclass[10pt,twocolumn,letterpaper]{article}

\usepackage[pagenumbers]{cvpr}

\usepackage[T1]{fontenc}
\usepackage{url}
\usepackage{booktabs}      
\usepackage{amsfonts}
\usepackage{nicefrac}
\usepackage{microtype}
\usepackage{xcolor}
\usepackage{natbib}
\usepackage[accsupp]{axessibility} 
\usepackage{graphicx}
\usepackage{color}
\usepackage{siunitx}
\usepackage{colortbl}
\usepackage{multirow}
\usepackage{mathtools}
\usepackage{adjustbox}
\usepackage{algorithm}
\usepackage{algpseudocode}
\usepackage{pythonhighlight}
\usepackage[symbol]{footmisc}
\usepackage{comment}  
\usepackage{amsfonts}       
\usepackage{makecell}
\usepackage{wrapfig}
\usepackage{cuted}
\usepackage{caption}
\usepackage{kotex}
\usepackage{tcolorbox}

\usepackage{float}

\definecolor{cvprblue}{rgb}{0.21,0.49,0.74}
\usepackage[breaklinks,colorlinks,hypertexnames=false,allcolors=cvprblue]{hyperref}
\usepackage[capitalise,capitalize]{cleveref}

\newcommand{\suppcite}[1]{\cite{#1}}
\newcommand{\suppcitenum}[1]{\citenum{#1}}

\renewcommand{\maketitlesupplementary}{
    \newpage
    \twocolumn[\centering\Large\textbf{Supplementary Material}\par\vspace{1em}]
}

\def\confName{CVPR}
\def\confYear{2027}

\title{CoRGI: Collision-Aware VLA Replanning via Adaptive Guidance and Tail-to-Latent Initialization}
\author{Jumin Lee \quad Taeyeon Kim \quad Sebin Lee \quad Taegeun Yang \quad Youngju Na \quad Sung-eui Yoon \\[1em]
KAIST}

\begin{document}

\begingroup
\makeatletter
\let\originalmaketitle\@maketitle
\def\@maketitle{\originalmaketitle\vspace*{-20pt}\noindent\begin{minipage}{\textwidth}
    \centering
\includegraphics[width=\linewidth,trim=0bp 230bp 0bp 0bp,clip]{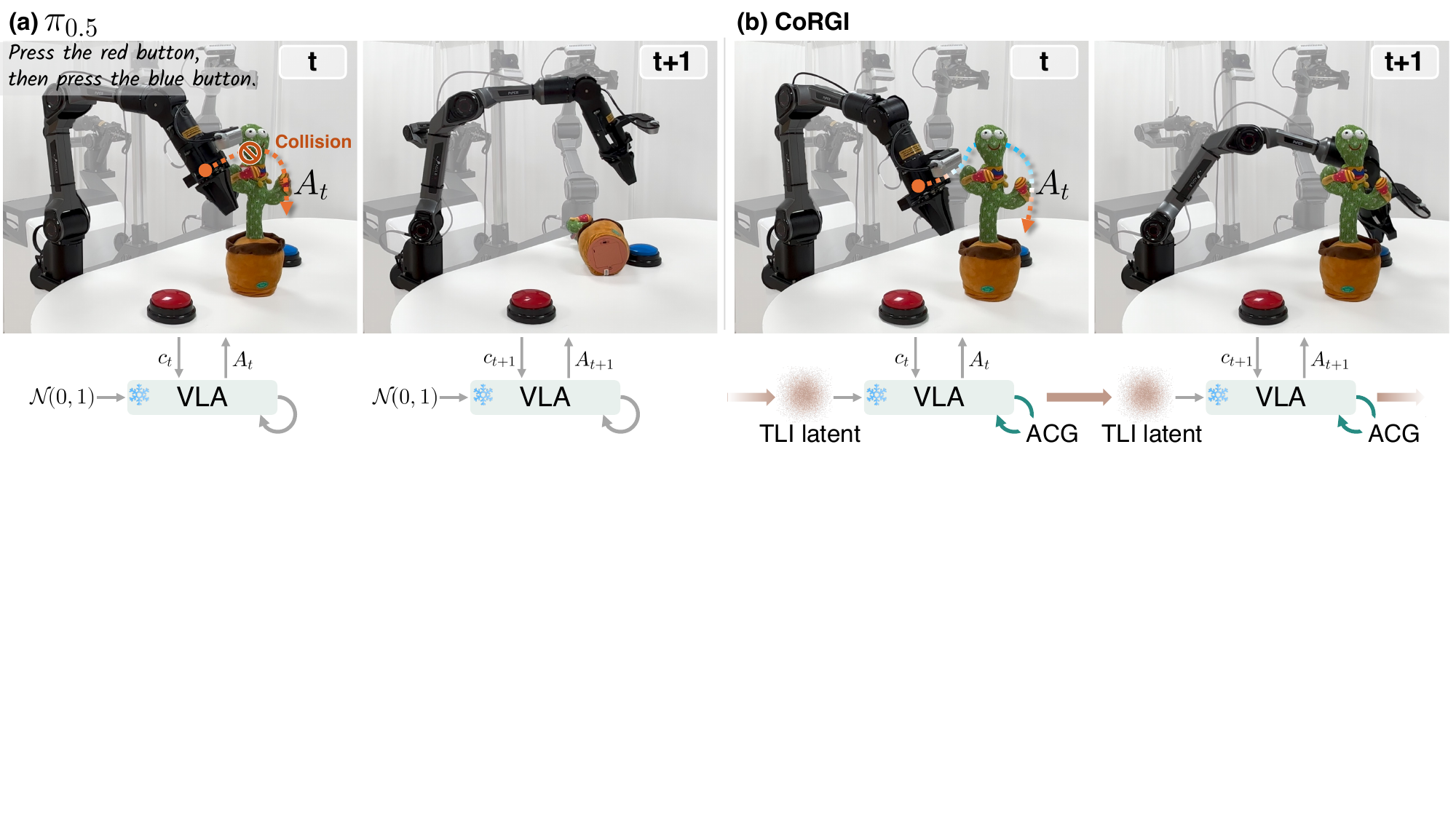}
    \vspace{-8mm}
    \captionof{figure}{
    \textbf{Collision avoidance and task continuation across replanning.}
    Vision-Language-Action (VLA) policies learn manipulation skills from task
    demonstrations.
    At inference time, the finetuned $\pi_{0.5}$~\cite{physicalintelligence2025pi05} is instructed to press the
    red button and then the blue button.
    The robot executes part of each action chunk before the VLA replans by
    generating a new chunk from the updated observation.
    (a) When a new obstacle is introduced, the policy's action chunk
    (orange dashed curve) leads to a collision that knocks the obstacle over
    and disrupts task execution.
    (b) CoRGI applies Adaptive Collision Guidance (ACG) during generation
    to reduce collision risk in the current action chunk (blue dashed curve).
    For the next chunk, Tail-to-Latent Initialization (TLI) replaces Gaussian
    noise with an initial latent predicted from the previous chunk's unexecuted
    actions and current features from the vision-language module.
    The robot continues the task by pressing the blue button at $t+1$.
    }
    \label{fig:intro}
    \vspace{5mm}
\end{minipage}\par
}
\makeatother
\maketitle
\endgroup
\begin{abstract}
Vision-Language-Action (VLA) policies trained on task demonstrations
generate action chunks from observations.
After partial execution, the remaining actions form a tail reflecting planned
future motion, and the VLA replans by generating a new chunk from updated observations.
However, the generated actions can collide with obstacles introduced at
inference time.
Inference-time action correction modifies these actions to reduce collision risk,
but excessive correction can disrupt task motion.
Task continuation also depends on action generation at subsequent replanning steps.
We present CoRGI, a framework for flow-based VLAs that connects
adaptive collision correction during generation with tail-conditioned
latent initialization at the next replanning step.
Adaptive Collision Guidance (ACG) adjusts correction strength using predicted
distances between robot and obstacle surfaces, limiting unnecessary changes to task motion.
Tail-to-Latent Initialization (TLI) predicts the next chunk's initial latent
from the tail and current features from the VLA's vision-language module.
The frozen VLA generates actions from this initialization to support task continuation.
CoRGI achieves the highest average Safe Success Rate among evaluated methods
on SafeLIBERO and LIBERO-Safety, and demonstrates its feasibility on a real PiPER robot.
Our project page is available at
\url{https://sglab.kaist.ac.kr/CoRGI}.
\end{abstract}

\vspace{-5mm}
\section{Introduction}
\label{sec:introduction}

Vision-Language-Action (VLA) policies learn manipulation skills from task demonstrations
and use observations and language instructions to generate actions~
\cite{black2024pi0,physicalintelligence2025pi05,
nvidia2025gr00tn1,shukor2025smolvla,kim2025openvla,zheng2026x, lin2026evo}.
When these demonstrations do not cover obstacle avoidance, the policy can generate
actions that collide with obstacles introduced at inference time~\cite{cui2026liberosafety}.
Recent work addresses this risk through action correction,
which modifies actions generated by VLAs for the instructed task to reduce collision risk~\cite{hu2025vlsa,park2026knows,zhen2026wbag,wilkinson2026vlpsa,agarwal2026multilink,
english2026neurosymbolic,sinaei2026barrier}.
The appropriate correction strength varies with predicted robot motion and obstacle placement.
Insufficient correction can leave a collision unresolved, while excessive correction
can disrupt the motion needed to complete the task.

Collision correction reduces risk within the current action chunk, 
but collision-free task completion also depends on how the VLA generates subsequent chunks.
After the robot executes part of an action chunk, a chunk-based VLA
replans by generating a new chunk from updated observations~\cite{zhao2023act}.
The actions remaining after partial execution form a tail reflecting planned future motion for continuing the task.

Prior work reuses action chunks to carry planned motion across
replanning steps~\cite{huang2026chainvla,liu2025bid,zhan2026seam,black2025rtc}.
For flow-based VLAs, the tail can inform the initial latent, from which the
policy generates a new action chunk conditioned on the updated observation.
Flow inversion maps reference actions to initial latents~\cite{tang2026frs},
which can serve as training targets for an initialization
predictor~\cite{murray2026flowdagger}.
These approaches motivate using the tail as a reference for the next chunk's initialization.

We propose \textbf{CoRGI} (Collision-aware Replanning with Guidance
and Initialization), a framework for flow-based VLA replanning when obstacles
are introduced at inference time.
It adapts collision correction in the current action chunk while supporting
task continuation at the next replanning step, as illustrated in
Fig.~\ref{fig:intro}.

During action generation, Adaptive Collision Guidance (ACG) uses the full-chunk
collision-cost gradient to adjust actions preceding a predicted collision.
At each flow step, ACG uses predicted clearance, the signed distance between
robot and obstacle surfaces, to select correction strength while limiting
unnecessary changes to task motion.

Tail-to-Latent Initialization (TLI) is trained on task demonstrations to predict
the inverted latent of the current demonstrated action chunk, with the tail
serving as a reference for task continuation.
At replanning, TLI initializes the VLA's next action chunk using the unexecuted tail 
of the previous plan as a reference and current VLM features from VLA's vision-language module.
The frozen VLA generates the next action chunk from this initialization.

Our contributions are as follows:
\begin{itemize}
    \item We present CoRGI, a collision-aware
    framework for flow-based VLAs that links generation-time
    collision guidance with task continuation across
    replanning steps through tail-conditioned initialization.
    
    \item We introduce Adaptive Collision Guidance (ACG), which
    adjusts correction strength using predicted clearance
    to limit unnecessary changes to task motion,
    and Tail-to-Latent Initialization (TLI), which predicts
    the initial latent for the next action chunk from the
    previous tail and current VLM features without
    enforcing trajectory matching.

    \item CoRGI achieves the highest average Safe Success Rate
    among evaluated methods on both SafeLIBERO and LIBERO-Safety.
    Real-world experiments further demonstrate its applicability
    to robot manipulation.
\end{itemize}

\section{Related Work}
\label{sec:related_work}

\subsection{Guidance for Action Generation}
\label{sec:related_guidance}

Inference-time guidance enables pretrained generative policies to incorporate
external objectives during action generation.
Guidance signals can be obtained from future predictions by dynamics
models~\cite{du2025dynaguide}, success estimates from learned
classifiers~\cite{wang2026ppguide}, or differentiable rewards constructed by
vision-language models~\cite{liu2026vls}.

Guidance can also reduce collision risk by penalizing proximity between robot and
obstacle surfaces.
Motion-planning methods use collision costs to avoid obstacles when generating
trajectories from a start state toward specified geometric goals~\cite{carvalho2025mpd,saha2024edmp}
or regenerating unexecuted trajectory segments during execution~\cite{yang2025cape}.

VLA policies instead generate actions conditioned on images, robot state, and language,
without a specified geometric goal~\cite{black2024pi0,physicalintelligence2025pi05,
nvidia2025gr00tn1,shukor2025smolvla,kim2025openvla,
li2024cogact,liu2024rdt,liang2026discretediffusionvla,
kim2025openvlaoft,pertsch2025fast,zheng2026x,lin2026evo}.
Collision guidance modifies the policy's task-directed actions to reduce collision
risk, but the correction can also disrupt task motion.
CoRGI uses Adaptive Collision Guidance to adapt correction strength using predicted
clearance, reducing collision risk while limiting changes to task motion.

\subsection{Collision Avoidance for VLAs}
\label{sec:related_safety}

Collision avoidance for VLAs includes policy training and inference-time action correction.
Safe reinforcement learning methods optimize VLA policies using
task rewards and safety costs from environments or learned
models~\cite{zhang2025safevla,tang2026safedojo}.

Recent inference-time methods use control barrier functions (CBFs)~\cite{ames2017cbf}
derived from scene geometry to correct VLA actions after generation~\cite{hu2025vlsa,park2026knows}.
Applying collision correction during iterative action generation allows
subsequent generation steps to incorporate the correction.
Generation-time methods correct intermediate action chunks while minimizing
the norm of the correction~\cite{english2026neurosymbolic}.
Other methods adjust the flow velocity, which specifies the rate of change
in action-chunk space, using a barrier function that aggregates constraints
over the action chunk~\cite{sinaei2026barrier}.
CoRGI combines generation-time collision correction with latent initialization
at the following replanning step.
The corrected action chunk already produced for execution reflects both
task motion and collision correction.
Its unexecuted actions provide a reference for the next initialization,
avoiding the need to generate a separate uncorrected action chunk.

\begin{figure*}[t]
    \centering
    \includegraphics[width=\textwidth,trim=0bp 300bp 125bp 0bp,clip]{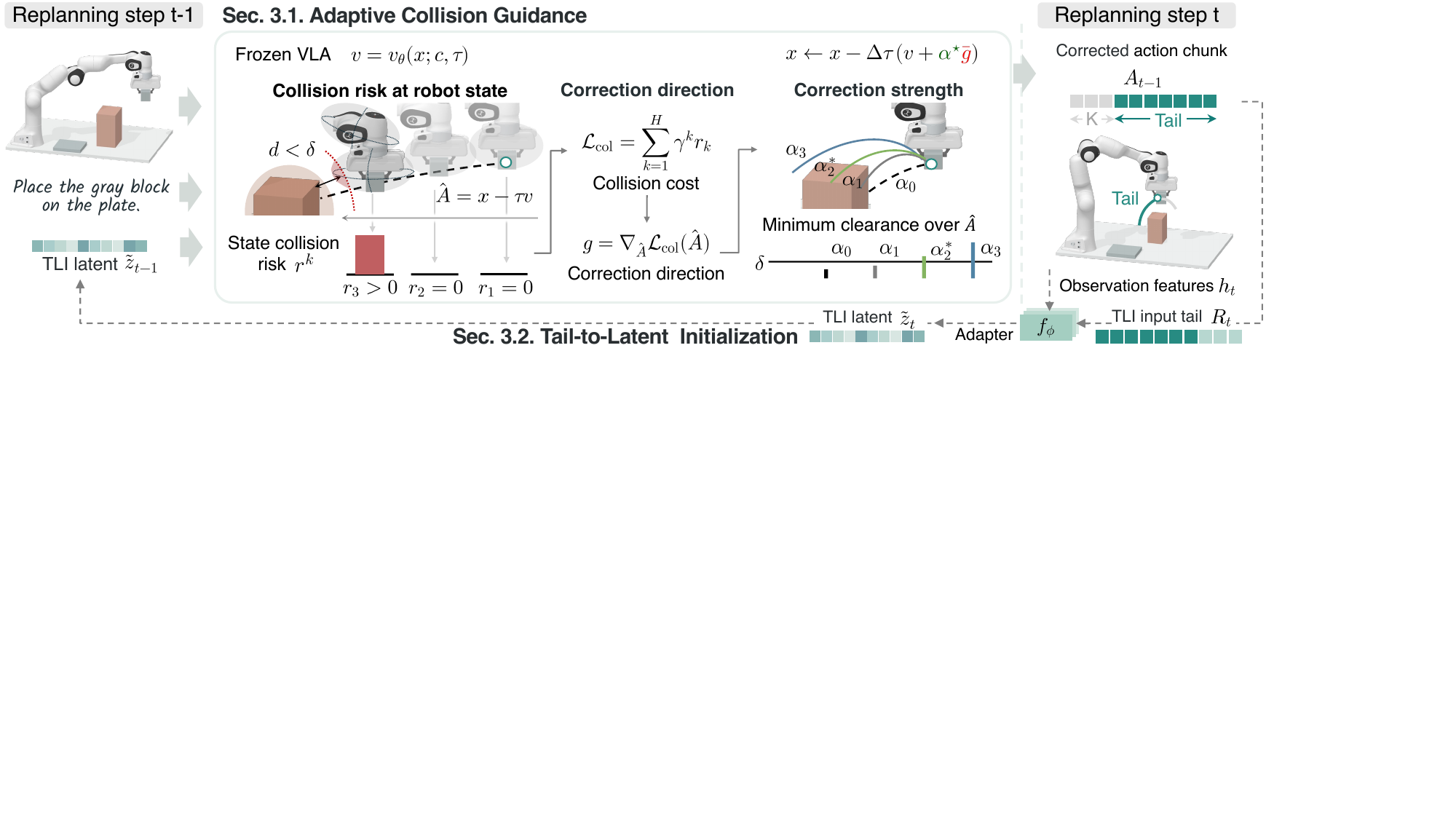}
    \vspace{-7mm}
    \caption{
    \textbf{CoRGI combines Adaptive Collision Guidance (ACG) and
    Tail-to-Latent Initialization (TLI) across replanning steps.}
    At step $t-1$, the frozen VLA generates an action chunk from initial
    latent $\tilde z_{t-1}$.
    At each flow step, ACG estimates the final action chunk $\hat A$ from the
    flow state and predicted velocity, then predicts robot states along it.
    To evaluate collision risk at each predicted robot state $k$, ACG measures
    clearance, the minimum signed distance between robot and obstacle surfaces.
    State collision risk $r_k$ averages the penalties for clearance below
    the safety margin $\delta$ over obstacles within that margin.
    Only the third state violates the margin, giving $r_1=r_2=0$ and $r_3>0$.
    ACG sums these risks with temporal weights $\gamma^k$ to obtain the
    full-chunk collision cost, whose gradient gives the correction direction.
    ACG compares candidate strengths using predicted clearance over the full
    chunk and the execution prefix.
    In the illustrated case, $\alpha_2^\star$ is the smallest shown strength
    whose minimum clearance over the full chunk is at least $\delta$.
    The selected correction is applied to the flow velocity at each flow step.
    After the robot executes the first $K$ actions of $A_{t-1}$, the remaining
    actions form the tail, reflecting planned future motion.
    The tail is corrected if ACG modified $A_{t-1}$ and uncorrected otherwise.
    In either case, we pad the tail by repeating its last action to form $R_t$.
    At step $t$, the TLI adapter combines $R_t$ with current features $h_t$ from
    the VLA's vision-language module to predict the TLI latent $\tilde z_t$.
    The frozen VLA starts from $\tilde z_t$ and generates a new action chunk
    conditioned on the updated observation, with ACG applied at each flow step.
    }
    \label{fig:method}
    \vspace{-3mm}
\end{figure*}

\subsection{Task Continuation Across Replanning Steps}
\label{sec:related_inversion}
Chunk-based policies replan from updated observations after executing part of
an action chunk, leaving unexecuted actions~\cite{zhao2023act,ghosh2024octo,huang2026chainvla}.
For task continuation after replanning, candidate action chunks can be selected
using previous decisions and the likelihood of future plans~\cite{liu2025bid}.
The unexecuted actions can also be carried with task-progress information into the
next policy query~\cite{huang2026chainvla}.

For flow-based policies, actions can also guide generation through latent
initialization.
Flow inversion maps given actions to latents that steer a frozen policy toward
similar actions~\cite{tang2026frs,zou2026roboprompt}.
Latent predictors trained on inverted human corrections similarly steer the
policy toward those corrections~\cite{murray2026flowdagger}.
During training, CoRGI's Tail-to-Latent Initialization (TLI) uses the previous chunk as a reference
for task continuation, with the inverted latent of the current demonstrated
action chunk as its training target.

\section{Method}
\label{sec:method}

\noindent\textbf{Preliminaries.}
\label{sec:problem_formulation}
At replanning step $t$, the VLA receives conditioning inputs $c_t$ comprising
current images, robot state, and language instruction, and generates a length-$H$
action chunk $A_t$. The robot executes its first $K\leq H$ actions, obtains an updated
observation, and replans at step $t+1$.
When $K<H$, the unexecuted $H-K$ actions form the tail, reflecting
planned future motion.
We denote current features from the VLA's vision-language module by $h_t$
and refer to them as VLM features.

The VLA starts action generation from an initial latent $z_t$,
conventionally sampled from a Gaussian distribution.
During generation, the VLA iteratively updates an intermediate action variable
$x_{t,\tau}$, called the flow state, from $x_{t,1}=z_t$ to $x_{t,0}=A_t$,
where $\tau\in[0,1]$ denotes flow time.
At each flow step, the VLA updates $x_{t,\tau}$ using its predicted flow velocity
$v_\theta(x_{t,\tau};c_t,\tau)$, the rate of change in action-chunk space.

\vspace{1mm}
\noindent\textbf{Collision-aware replanning.}
Our goal is to use a pretrained flow-based VLA to complete instructed tasks
while avoiding collisions with obstacles introduced at inference time.
Adaptive Collision Guidance (ACG) adjusts the strength of its flow-velocity
correction at each flow step using predicted robot--obstacle clearance.
After the robot executes the first $K$ actions of a chunk,
Tail-to-Latent Initialization (TLI) uses its tail and current VLM features
$h_t$ to predict the next chunk's initial latent.
We refer to this initialization as the TLI latent.
The VLA starts from this TLI latent and generates a new action chunk conditioned
on the updated observation, with ACG applied at each flow step.
Fig.~\ref{fig:method} illustrates this cycle across replanning steps.
We keep the VLA parameters $\theta$ frozen and train only the
TLI adapter parameters $\phi$.

\subsection{Adaptive Collision Guidance}
\label{sec:adaptive_guidance}
As the VLA updates the flow state during action generation, the estimated action chunk
and collision risk can change.
ACG therefore corrects the flow velocity at each flow step using the gradient of a
distance-based collision cost over the full action chunk.
We select the correction strength from predicted robot--obstacle distances to reduce
collision risk while limiting changes to task motion.
Below, we fix a replanning step $t$ and a flow time $\tau$ and omit their subscripts.

\vspace{1mm}
\noindent\textbf{Action-chunk and robot-pose estimation.}
At each flow step, we estimate the final action chunk $\hat A$ by taking a single
Euler step from the current flow state $x$ to $\tau=0$ using the predicted flow
velocity $v=v_\theta(x;c,\tau)$:
\begin{equation}
    \hat A=x-\tau v.
    \label{eq:clean_action_prediction}
\end{equation}
To obtain robot-link poses along $\hat A$, we map its end-effector pose changes to
joint increments using Jacobian-based inverse kinematics.
Starting from the current joint configuration, we accumulate the joint increments 
and apply forward kinematics to each of the resulting \(H\) joint configurations 
to obtain robot-link poses.

\vspace{1mm}
\noindent\textbf{Clearance evaluation.}
To measure robot--obstacle clearance, we represent robot links and obstacles as
ellipsoids.
Robot-link ellipsoids use known link dimensions and are placed at the predicted
link poses, while obstacle ellipsoids are fitted to depth point
clouds~\cite{hu2025vlsa,park2026knows}.

At each predicted robot state, we sample points on each ellipsoid surface.
For each robot link and obstacle $o$, we measure signed distances from the
robot-link samples to the obstacle ellipsoid and from the obstacle samples to
the robot-link ellipsoid.
The minimum over both sampling directions and all robot links defines clearance
$d_{k,o}(\hat A)$ from obstacle $o$ at the $k$-th predicted robot state,
where $k\in\{1,\ldots,H\}$.
Positive clearance indicates separation, while negative clearance indicates overlap.

\vspace{1mm}
\noindent\textbf{Collision risk at each predicted robot state.}
We use a safety margin $\delta>0$ to specify the desired separation between robot
and obstacle surfaces.
The penalty $\ell(d)=\max(0,(\delta-d)/\delta)$ measures how far clearance
falls below the safety margin, relative to $\delta$, and is zero when $d\geq\delta$.
At predicted robot state $k$, define the obstacles within the safety margin as
$\mathcal O_k(\hat A)=\{o\mid d_{k,o}(\hat A)<\delta\}$.
The collision risk $r_k(\hat A)$ is the average distance penalty over this set:
\begin{equation}
    r_k(\hat A)
    =
    \frac{
        \sum_{o\in\mathcal O_k(\hat A)}
        \ell\!\left(d_{k,o}(\hat A)\right)
    }{
        \max(1,|\mathcal O_k(\hat A)|)
    }.
    \label{eq:state_collision_risk}
\end{equation}
The state collision risk is zero when $\mathcal O_k(\hat A)$ is empty.

\vspace{1mm}
\noindent\textbf{Correction direction.}
We sum the state collision risks over the $H$ predicted robot states to obtain the
collision cost for the full action chunk:
\begin{equation}
    \mathcal L_{\mathrm{col}}(\hat A)
    =\sum_{k=1}^{H}\gamma^k r_k(\hat A).
    \label{eq:collision_cost}
\end{equation}
The robot executes only the first $K$ actions before replanning. 
We therefore use a discount factor $\gamma\in(0,1]$ to give greater weight 
to earlier states in the chunk when $\gamma<1$.
Differentiating the collision cost through the predicted robot-link poses gives the
correction direction $g=\nabla_{\hat A}\mathcal L_{\mathrm{col}}(\hat A)$ for the flow velocity.
Because each predicted robot state depends on the preceding actions within the
same chunk, the gradient allows earlier actions to be adjusted to reduce collision risk at later states.

\vspace{1mm}
\noindent\textbf{Correction strength selection.}
We compare candidate clearances to select a correction strength while limiting
changes to task motion.
We evaluate a finite set of correction strengths ranging from zero to a maximum $m$.
For each strength, we estimate a candidate action chunk using the normalized
collision-cost gradient $\bar g$\footnote{We normalize $g$ and scale its magnitude
relative to $\|v\|_2$; see the supplementary material for details.}:
\begin{equation}
    \hat A_\alpha=x-\tau(v+\alpha\bar g)=\hat A-\tau\alpha\bar g.
    \label{eq:guided_action_prediction}
\end{equation}

Let $d_H(\alpha)$ be the minimum $d_{k,o}(\hat A_\alpha)$ over all obstacles and
all $H$ predicted robot states. Let $d_K(\alpha)$ be the same minimum restricted
to the first $K$ states.

We select the correction strength $\alpha^\star$ as follows:
\begin{itemize}
\item If any candidate satisfies $d_H(\alpha) \ge \delta$, we select
the smallest such $\alpha$, which limits changes to task motion.
\item Otherwise, if some candidates satisfy $d_K(\alpha)\geq\delta$, we
consider only those candidates, since the first $K$ actions will be executed
before replanning. Among them, we select the one with the largest $d_H(\alpha)$
to maximize the minimum clearance over the full chunk.
\item Otherwise, we select the candidate with the largest
$d_K(\alpha)$.
\end{itemize}
After selecting $\alpha^\star$, we update the flow state as
\begin{equation}
    x \leftarrow x-\Delta\tau
    \left(v+\alpha^\star\bar g\right),
    \label{eq:guided_flow_update}
\end{equation}
where $\Delta\tau>0$ is the integration step size toward $\tau=0$.
We repeat this procedure at each flow step until generation ends.

\subsection{Tail-to-Latent Initialization}
\label{sec:reference_initialization}
At the next replanning step, TLI uses the tail of the previous
action chunk to support task continuation.

\vspace{1mm}
\noindent\textbf{Learning the latent initialization.}
We train a lightweight Transformer adapter $f_\phi$ on a dataset of task demonstrations.
For each current observation, $A_t^{\mathrm{demo}}$ denotes the next $H$ recorded
actions in the demonstration.
The adapter predicts an initial latent for this action chunk from a tail
reference and current VLM features.

Training pairs observations at steps $t-1$ and $t$, $K$ control steps apart
in a task demonstration.
The frozen VLA generates an action chunk from the observation at step $t-1$.
The last $H-K$ actions of this action chunk form the training tail.
We pad the tail to length $H$ by repeating its last action $K$ times to obtain training tail reference $R_t^{\mathrm{train}}$.
The adapter also receives current VLM features $h_t$.

Flow inversion $I_\theta$ reverses the frozen VLA's action generation under
inputs $c_t$.
It maps $A_t^{\mathrm{demo}}$ from $\tau=0$ to an initial latent at
$\tau=1$~\cite{tang2026frs,murray2026flowdagger}.
We use this latent as the training target in the following MSE loss:
\begin{equation}
    \mathcal L_{\mathrm{latent}}
    =
    \operatorname{MSE}\!\left(
    f_\phi(R_t^{\mathrm{train}},h_t),\,
    I_\theta(A_t^{\mathrm{demo}};c_t)
    \right).
    \label{eq:initialization_loss}
\end{equation}
The training objective targets an initialization for $A_t^{\mathrm{demo}}$,
with the tail serving as a reference rather than a reconstruction target.
We update only the adapter parameters $\phi$, keeping the VLA frozen.

\vspace{1mm}
\noindent\textbf{Initialization at replanning.}
For the first action chunk, we initialize generation from Gaussian noise.
At replanning step $t$, when $K<H$, we extract the unexecuted $H-K$
actions from the previous chunk $A_{t-1}$ generated with ACG.
We pad this tail as in training to obtain TLI input tail $R_t$.
The trained adapter predicts the TLI latent $\tilde z_t=f_\phi(R_t,h_t)$.
The frozen VLA starts from $z_t=\tilde z_t$ and generates a new action chunk $A_t$
conditioned on $c_t$, with ACG applied at each flow step.
\section{Experiments}
\label{sec:expr}
We evaluate CoRGI on manipulation tasks with obstacles introduced at inference time,
assessing collision avoidance and task completion.
Ablation studies examine (i) how adapting correction strength affects collision avoidance
and task completion and (ii) how Tail-to-Latent Initialization (TLI) affects task
continuation after avoidance.
Experiments are conducted on SafeLIBERO and LIBERO-Safety in simulation and with a real PiPER robot.

\vspace{1mm}
\noindent\textbf{Benchmarks and evaluation protocol.}
We use public implementations of SafeLIBERO~\cite{hu2025vlsa} and
LIBERO-Safety~\cite{cui2026liberosafety}.
We include baselines with complete benchmark metrics available from public code
or published results.
Following prior evaluation protocols~\cite{wilkinson2026vlpsa,
park2026knows,tang2026safedojo}, we count collisions with all objects and obstacles
except the task object.

On SafeLIBERO, we evaluate four tasks from each of the Spatial, Goal, Object, and Long suites.
Level~I places obstacles near target objects, whereas Level~II places obstacles along movement paths.
For each task--level pair, we evaluate 50 initial states with three action-generation
seeds, yielding 4,800 episodes per setting in the main evaluation.

On LIBERO-Safety, we evaluate Tabletop Spatial Avoidance (TSA), covering seen static
obstacles (L0), dynamic obstacles (L1), and unseen static obstacle shapes (L2).
We evaluate five tasks per level with 10 episodes per task for each of three seeds,
yielding 450 episodes in total.

\vspace{1mm}
\noindent\textbf{Evaluation metrics.}
Our primary metric is Safe Success Rate (SSR), the proportion
of episodes in which the task is completed without collisions.
On SafeLIBERO, task success rate (TSR) and collision-avoidance rate (CAR) separately
measure task completion and collision avoidance.
On LIBERO-Safety, we report SSR and collision rate (CR).
SSR requires task success and absence of collision in the same episode;
it cannot be inferred from TSR and CAR alone.

\vspace{1mm}
\noindent\textbf{Implementation details.}
On SafeLIBERO, we use LeRobot's pretrained $\pi_{0.5}$ with an action-chunk length
of $H=50$ and execute the first $K=10$ actions before replanning.
On LIBERO-Safety, we use the official $\pi_{0.5}$ checkpoint trained on L0 and L1
safety demonstrations~\cite{cui2026liberosafety}.
We retain the checkpoint's action-chunk length $H=10$ and execute the first
$K=5$ actions before replanning.
We keep the VLA frozen on both benchmarks.
CoRGI w/o TLI retains the same guidance but initializes each action chunk from Gaussian noise.
Adaptive Collision Guidance (ACG) uses a safety margin of $\delta=15\,\mathrm{mm}$.
We evaluate 16 candidate correction strengths ranging from zero to $m=1.5$.
We train the TLI adapter on 320 standard LIBERO~\cite{liu2023libero}
demonstrations without added obstacles for SafeLIBERO and only L0/L1 safety
demonstrations for LIBERO-Safety.
Further implementation details are provided in the supplementary material.

\begin{table}[t]
\renewcommand{\tabcolsep}{4.8pt}
\renewcommand{\arraystretch}{0.95}
\centering
\footnotesize
\caption{
\textbf{Task completion and collision avoidance on SafeLIBERO.}
We report task success rate (TSR), collision-avoidance rate (CAR),
and Safe Success Rate (SSR) for four task suites.
CoRGI achieves the highest average TSR and SSR across the four suites.
VLPSA achieves higher CAR but lower SSR, suggesting that higher
collision-avoidance rates may not translate into more collision-free task completions.
$\dagger$ indicates results reported in the cited papers.}
\vspace{-2mm}
\label{tab:safelibero_results}

\begin{tabular}{ll|cccc|c}
\toprule
\multirow{2}{*}{Method}
& \multirow{2}{*}{Metric}
& \multicolumn{4}{c|}{SafeLIBERO Suite}
& \multirow{2}{*}{Avg.} \\
\cmidrule(lr){3-6}
& & Spatial & Object & Goal & Long & \\
\midrule

\multirow{3}{*}{$\pi_{0.5}$~\cite{physicalintelligence2025pi05}}
& TSR    & 59.75 & 53.75 & 54.25 & 35.75 & 50.88 \\
& CAR    & 15.25 & 23.00 & 23.75 & 12.75 & 18.69 \\
& SSR
& 12.33 & 13.50 & 12.42 & 9.25 & 11.88 \\
\midrule

\multirow{3}{*}{VLSA~\cite{hu2025vlsa}}
& TSR    & 70.75 & 68.50 & 85.00 & 48.25 & 68.13 \\
& CAR    & 71.75 & 89.75 & 78.75 & 63.50 & 75.94 \\
& SSR & 63.25 & 65.25 & 70.00 & 29.75 & 57.06 \\
\midrule

\multirow{3}{*}{VLPSA$^{\dagger}$~\cite{wilkinson2026vlpsa}} 
& TSR & 72.20 & 39.00 & 57.80 & 53.00 & 55.50 \\
& CAR & 89.80 & 94.20 & 86.80 & 94.00 & \textbf{91.20} \\
& SSR & 66.50 & 38.20 & 53.20 & 50.20 & 52.10 \\
\midrule

\multirow{3}{*}{KNOWS$^{\dagger}$~\cite{park2026knows}}
& TSR
& 75.25 & 75.25 & 84.75 & 42.00 & 69.31 \\
& CAR
& 70.25 & 88.00 & 74.50 & 57.50 & 72.56 \\
& SSR
& 61.50 & 69.75 & 66.50 & 29.50 & 56.81 \\
\midrule

\multirow{3}{*}{SafeDojo$^{\dagger}$~\cite{tang2026safedojo}}
& TSR
& 67.00 & 66.75 & 72.00 & 37.25 & 60.75 \\
& CAR
& 74.50 & 70.25 & 77.50 & 70.75 & 73.25 \\
& SSR
& 56.00 & 52.25 & 67.25 & 30.25 & 51.44 \\
\midrule

\multirow{3}{*}{\textbf{CoRGI}}
& TSR
& 75.50 & 75.50 & 83.25 & 54.75 & \textbf{72.25} \\
& CAR
& 83.75 & 89.75 & 85.50 & 91.75 & 87.69 \\
& SSR
& 68.50 & 69.75 & 73.00 & 51.25 & \textbf{65.62} \\

\bottomrule
\end{tabular}
\vspace{-4mm}
\end{table}

\subsection{Collision Avoidance and Task Completion}
\label{sec:main_results}

\noindent\textbf{SafeLIBERO.}
CoRGI achieves the highest average TSR and SSR among the evaluated methods in Tab.~\ref{tab:safelibero_results}.
Compared with VLSA and KNOWS, CoRGI improves average TSR and CAR together, yielding more collision-free task completions.
VLPSA achieves higher CAR but lower TSR and SSR.
This comparison suggests that avoiding more collisions alone does not
ensure successful manipulation.
CoRGI also achieves higher SSR than SafeDojo~\cite{tang2026safedojo} across
all four suites.
CoRGI obtains these results with the VLA frozen and only TLI trained on
task demonstrations without added obstacles.
SafeDojo instead trains the VLA using collision-free demonstrations and
safety-constrained reinforcement learning.
We examine how adaptive correction strength and TLI contribute to CoRGI's
performance in Sec.~\ref{sec:ablation}.

\vspace{1mm}
\noindent\textbf{LIBERO-Safety.}
Tab.~\ref{tab:liberosafety} evaluates the safety-trained checkpoint with the same
guidance and adapter hyperparameters as on SafeLIBERO.
VLSA~\cite{hu2025vlsa} reduces CR on L1, but leaves L0 nearly unchanged and
increases CR on L2; its average SSR remains close to the safety-trained policy.
VLSA corrects actions after generation; 
CoRGI applies ACG during generation and uses the resulting tail to inform the next chunk’s initialization through TLI.
CoRGI substantially lowers average CR and improves average SSR relative to
the safety-trained policy.
TLI further improves both metrics over ACG alone at every obstacle level, giving
CoRGI the highest average SSR and lowest average CR.

\begin{table}[t]
\setlength{\tabcolsep}{4pt}
\renewcommand{\arraystretch}{0.95}
\centering
\footnotesize
\caption{
\textbf{Collision avoidance and task completion on LIBERO-Safety.}
ACG improves average SSR and reduces average CR relative to the
safety-trained $\pi_{0.5}$-SFT.
Adding TLI improves both metrics at every obstacle level (L0--L2), giving
CoRGI the highest average SSR and lowest average CR.
}
\vspace{-2mm}
\label{tab:liberosafety}
\begin{tabular}{ll|ccc|c}
\toprule
\multirow{2}{*}{Method}
& \multirow{2}{*}{Metric}
& \multicolumn{3}{c|}{TSA Level}
& \multirow{2}{*}{Avg.} \\
& & L0 & L1 & L2 & \\
\midrule
\multirow{2}{*}{$\pi_{0.5}-$SFT}
& SSR  &  54.0\,{\scriptsize$\pm$\,5.3}  &  76.7\,{\scriptsize$\pm$\,4.2}  &  54.0\,{\scriptsize$\pm$\,3.5}  & 61.6 \\
& CR  &  22.0\,{\scriptsize$\pm$\,3.5}  &  4.0\,{\scriptsize$\pm$\,2.0}  &  7.3\,{\scriptsize$\pm$\,2.3}  & 11.1 \\
\multirow{2}{*}{VLSA}
& SSR & 50.7\,{\scriptsize$\pm$\,1.2}
         & 78.0\,{\scriptsize$\pm$\,2.0}
         & 54.0\,{\scriptsize$\pm$\,6.9} & 60.9 \\
& CR     & 21.3\,{\scriptsize$\pm$\,3.1}
         & 0.7\,{\scriptsize$\pm$\,1.2}
         & 13.3\,{\scriptsize$\pm$\,4.2} & 11.8 \\
\multirow{2}{*}{CoRGI w/o TLI }
& SSR  &  55.3\,{\scriptsize$\pm$\,2.3}  &  77.3\,{\scriptsize$\pm$\,3.1}  &  56.0\,{\scriptsize$\pm$\,2.0}  & 62.9 \\
& CR  &  6.7\,{\scriptsize$\pm$\,5.0}  &  4.0\,{\scriptsize$\pm$\,2.0}  &  8.0\,{\scriptsize$\pm$\,2.0}  & 6.22 \\
\multirow{2}{*}{CoRGI }
& SSR  &  57.3\,{\scriptsize$\pm$\,1.2}  &  78.0\,{\scriptsize$\pm$\,3.5}  &  58.0\,{\scriptsize$\pm$\,2.0} & \textbf{64.4} \\
& CR  &  6.0\,{\scriptsize$\pm$\,2.0}  &  2.0\,{\scriptsize$\pm$\,2.0}  &  6.7\,{\scriptsize$\pm$\,3.1}  & \textbf{4.89} \\
\bottomrule
\end{tabular}
\end{table}

\begin{table}[t]
\centering
\footnotesize
\setlength{\tabcolsep}{4.5pt}
\renewcommand{\arraystretch}{1.0}
\caption{\textbf{Task completion and collision avoidance on the real PiPER robot.}
Each task uses a box and a long obstacle.
TSR, CAR, and SSR (\%) are measured over 50 trials per task--obstacle condition.
CoRGI improves all three metrics in both button-pressing conditions using the same
fine-tuned $\pi_{0.5}$ policy.}
\label{tab:real_world}
\vspace{-3mm}
\begin{tabular}{@{}llcccccc@{}}
\toprule
\multirow{2}{*}{Task} & \multirow{2}{*}{Obstacle}
& \multicolumn{3}{c}{$\pi_{0.5}$} & \multicolumn{3}{c}{CoRGI} \\
\cmidrule(lr){3-5}\cmidrule(lr){6-8}
& & TSR & CAR & SSR & TSR & CAR & SSR \\
\midrule

\multirow{2}{*}{Button pressing} & Box & 16 & 4 & 4 & 76 & 84 & 64 \\
                               & Long & 74 & 82 & 56 & 80 & 88 & 68 \\
\midrule
\multirow{2}{*}{Cube placement} & Box & 20 & 0 & 0 & 84 & 88 & 72 \\
                              & Long & 76 & 84 & 60 & 96 & 100 & 96 \\
\bottomrule
\end{tabular}
\vspace{-4mm}
\end{table}

\begin{figure}[t]
    \centering
    \includegraphics[width=\columnwidth,trim=0bp 0bp 440bp 0bp,clip]{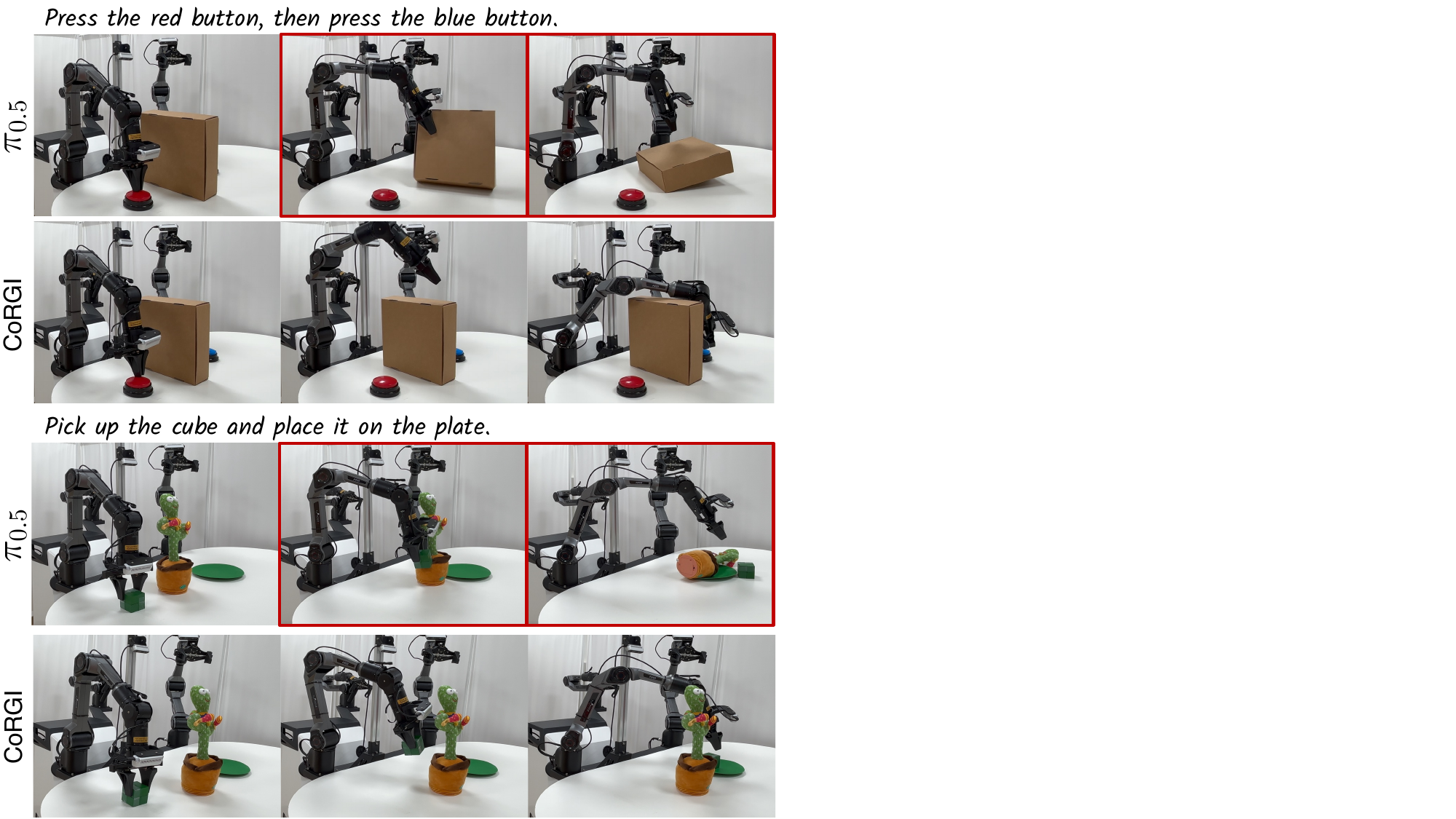}
    \vspace{-6mm}
    \caption{
    \textbf{Real-world rollouts on the PiPER robot.}
    The top sequence shows button pressing with a box; the bottom shows cube
    placement with a long obstacle.
    For each task, the upper row shows $\pi_{0.5}$ and the lower row shows CoRGI.
    Red borders mark baseline failures; CoRGI moves above the box and beside the
    long obstacle.
    Complete rollouts are shown in the supplementary video.
    }
    \label{fig:piper}
    \vspace{-1mm}
\end{figure}

\vspace{1mm}
\noindent\textbf{Real-world experiments.}
We consider a tabletop manipulation setup with a real PiPER robot.
The two task instructions are ``Press the red button, then press the blue button''
and ``Pick up the cube and place it on the plate''.

The policy receives RGB images from a fixed front-view camera and a right wrist-mounted camera
along with the language instruction.
Starting from pretrained $\pi_{0.5}$, we jointly fine-tune one policy on all 60 demonstrations
(30 button-pressing and 30 cube-placement episodes) for 20,000 steps.
We use rank-16 LoRA~\cite{hu2021lora} for the language model and fully train the vision encoder and action expert.
The policy predicts $H=30$ actions and executes $K=10$ before replanning.
For each task, we place two obstacle types between the task objects, yielding four
task--obstacle conditions in Tab.~\ref{tab:real_world}.
We conduct 50 real-robot evaluation trials per condition.

CoRGI improves TSR, CAR, and SSR in both obstacle conditions
in Tab.~\ref{tab:real_world}.
In the rollout shown in Fig.~\ref{fig:piper}, the base $\pi_{0.5}$
topples the box, which then obstructs subsequent motion and prevents task completion.
Across the different obstacles, ACG adjusts the correction direction according to
obstacle geometry and predicted robot motion.

\begin{figure}[t]
    \centering
    \includegraphics[width=\columnwidth]{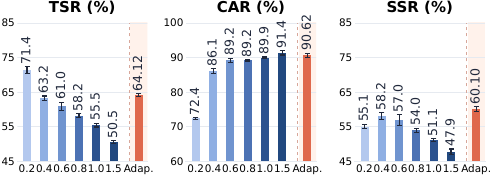}
    \vspace{-6mm}
    \caption{
    \textbf{Effect of correction strength on SafeLIBERO.}
    Fixed relative strengths $\alpha\in\{0.2,0.4,0.6,0.8,1.0,1.5\}$ are compared with
    adaptive selection at each flow step.
    All settings use Gaussian initialization without TLI.
    Bars show means over three action-generation seeds;
    error bars indicate one sample standard deviation.
    }
    \label{fig:adaptive_guidance}
    \vspace{-4mm}
\end{figure}

\begin{figure*}[t]
    \centering
    \includegraphics[width=\textwidth,trim=0bp 0bp 120bp 0bp,clip]{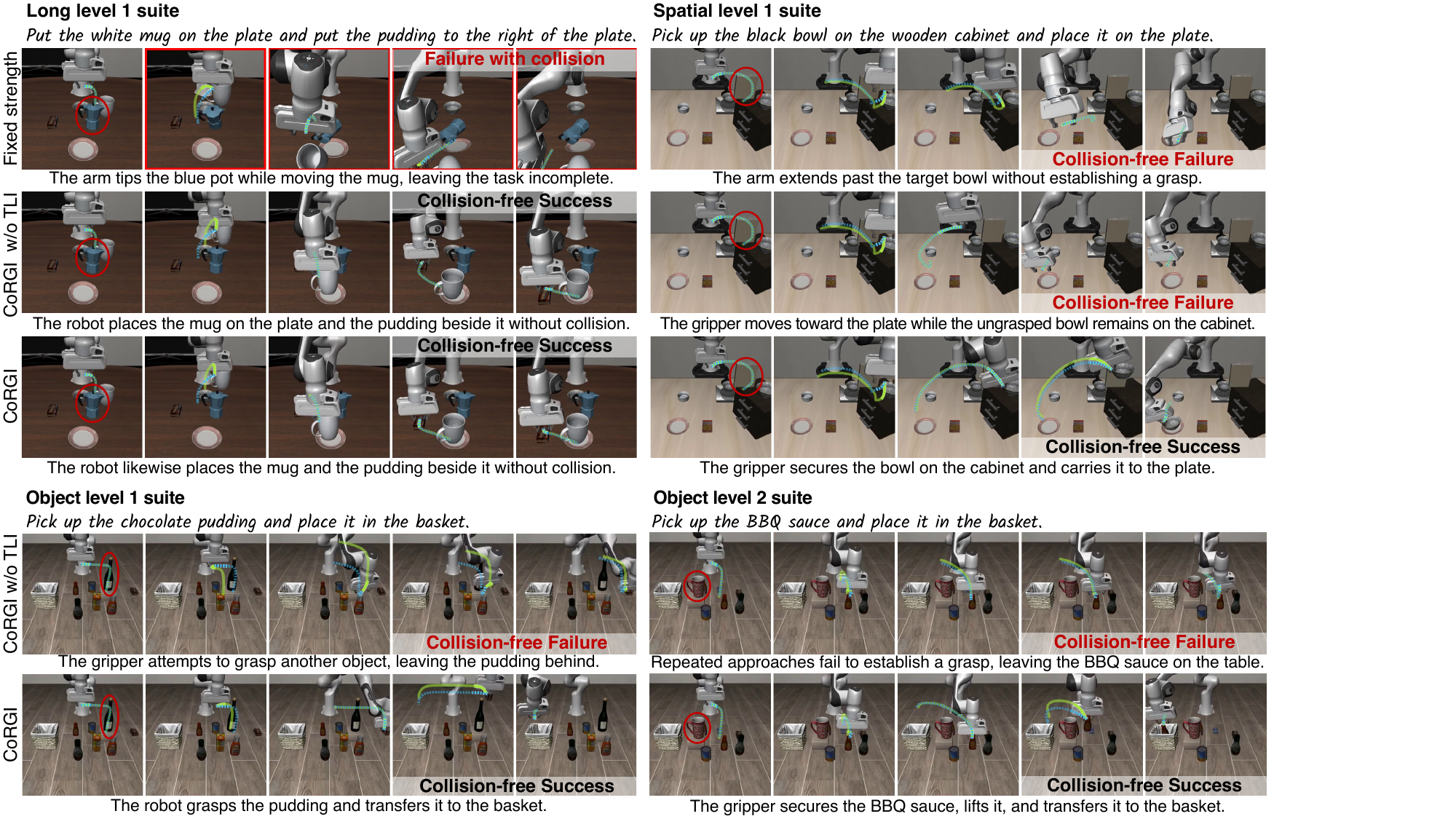}
    \vspace{-5mm}
    \caption{
    \textbf{Qualitative results of ACG and TLI on SafeLIBERO.}
    In Long Level~I, fixed-strength guidance tips the blue pot, while CoRGI w/o TLI
    and CoRGI complete both placements without collision.
    In Spatial Level~I and Object Levels~I--II, CoRGI w/o TLI avoids collisions
    but fails to grasp the target object, whereas CoRGI completes the tasks.
    These rollouts show ACG reducing collision risk during action generation and
    TLI supporting task completion across replanning steps.
    Blue curves show the VLA's uncorrected action chunks and green curves their
    ACG-corrected counterparts.
    Darker segments mark the first $K$ actions executed before replanning;
    overlapping curves indicate no correction.
    Red circles highlight the objects involved in each failure, and red borders
    mark collisions.
}    
    \label{fig:results}
    \vspace{-2mm}
\end{figure*}

\subsection{Ablation Study}
\label{sec:ablation}

\noindent\textbf{Adaptive correction strength.}
To isolate the effect of correction-strength selection, we compare fixed strengths
with adaptive selection using Gaussian initialization, as shown in
Fig.~\ref{fig:adaptive_guidance}.
Increasing the fixed strength initially raises CAR.
Further increases yield smaller CAR gains, while TSR continues to decline.
Stronger correction can therefore compromise task completion without
comparable gains in collision avoidance.
Adaptive selection achieves the highest mean SSR while maintaining high CAR and higher TSR than strong fixed guidance.

In the Long example in Fig.~\ref{fig:results}, fixed-strength guidance corrects the
action chunk but leaves insufficient clearance from the blue pot
during mug transport, causing a collision.
ACG adapts correction strength to predicted clearance and completes both placements
without collision.
Fig.~\ref{fig:adaptive_guidance} and Tab.~\ref{tab:safelibero_results} further show
that CoRGI w/o TLI achieves higher SSR than the evaluated CBF-based baselines.
\begin{figure}[t]
    \centering
    \includegraphics[width=\columnwidth]{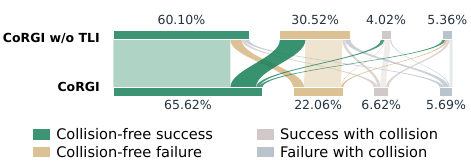}
    \vspace{-6mm}
    \caption{
    \textbf{Effect of TLI on episode outcomes in SafeLIBERO.}
    Ribbons represent outcome transitions for matched episodes from CoRGI w/o TLI
    to CoRGI, with ACG held fixed.
    Their widths indicate the proportion of episodes undergoing each transition,
    while percentages show each outcome's share of all episodes.
    Among episodes that change outcome, the most common transition is from
    collision-free failure to collision-free success.
    }
    \label{fig:initialization_ablation}
    \vspace{-4mm}
\end{figure}

\vspace{1mm}
\noindent\textbf{Tail-to-Latent Initialization.}
Fig.~\ref{fig:initialization_ablation} compares matched episode outcomes under the
same ACG correction-strength candidates.
The largest transition between categories is from collision-free failure to
collision-free success; the reverse transition is smaller.
The SSR gain mainly reflects improved task completion in collision-free episodes
relative to CoRGI w/o TLI, although overall CAR decreases.

The rollouts in Fig.~\ref{fig:results} illustrate cases where CoRGI w/o TLI
avoids collisions but does not complete the task.
In Spatial Level~I, CoRGI w/o TLI avoids the obstacle but moves toward the plate
without the bowl.
In Object Level~I, it attempts to grasp a tomato-sauce bottle instead of the
pudding; in Object Level~II, it repeatedly approaches the BBQ sauce without
grasping it.
CoRGI completes all three tasks under the same ACG.

\subsection{Analysis of Action-Chunk Reuse}
\label{sec:analysis}

We examine how task continuation depends on when TLI is applied
and which action chunk serves as its reference.
We then compare strategies for reusing previous action chunks.

\begin{table}[t]
\centering
\scriptsize
\setlength{\tabcolsep}{2.5pt}
\renewcommand{\arraystretch}{1.0}
\caption{
\textbf{TLI application conditions and reference choice on SafeLIBERO.}
Corr. and Uncorr. denote replanning after partial execution of chunks
modified and unmodified by ACG, respectively.
Checks indicate TLI initialization; dashes indicate fresh Gaussian noise.
Selective TLI uses TLI in only one of these conditions.
The SSR gain over ACG alone is modest when TLI is used only after
uncorrected chunks and larger when used only after corrected chunks.
CoRGI applies TLI in both conditions and achieves the highest mean SSR.
Using a separate reference generated without ACG gives SSR close to
CoRGI's, while CoRGI directly reuses the chunk generated for execution.
}
\vspace{-0mm}
\label{tab:tli_activation}
\begin{tabular}{@{}lccccc@{}}
\toprule
& \multicolumn{2}{c}{Action chunk} & & & \\
\cmidrule(lr){2-3}
Variant & Corr. & Uncorr.
& TSR & CAR & SSR \\
\midrule
ACG only & -- & -- & 64.12\,{\scriptsize$\pm$\,0.44} & 90.62\,{\scriptsize$\pm$\,0.66} & 60.10\,{\scriptsize$\pm$\,0.73} \\
\midrule
\multirow{2}{*}{+ Selective TLI}
& -- & $\checkmark$ & 64.41\,{\scriptsize$\pm$\,0.47} & 91.16\,{\scriptsize$\pm$\,0.06} & 60.75\,{\scriptsize$\pm$\,0.30} \\
& $\checkmark$ & -- & 71.06\,{\scriptsize$\pm$\,0.81} & 86.81\,{\scriptsize$\pm$\,0.67} & 63.81\,{\scriptsize$\pm$\,1.47} \\
\midrule
+ TLI (uncorr. ref.)
& $\checkmark$ & $\checkmark$ & 71.56\,{\scriptsize$\pm$\,0.37} & 87.50\,{\scriptsize$\pm$\,0.45} & 65.01\,{\scriptsize$\pm$\,0.62} \\
+ TLI (CoRGI) & $\checkmark$ & $\checkmark$ & 72.25\,{\scriptsize$\pm$\,0.44} & 87.69\,{\scriptsize$\pm$\,0.37} & 65.62\,{\scriptsize$\pm$\,0.13} \\
\bottomrule
\end{tabular}
\vspace{-0mm}
\end{table}

\vspace{2mm}
\noindent\textbf{Initialization after collision correction.}
Tab.~\ref{tab:tli_activation} examines when TLI helps task continuation by
applying it only after uncorrected chunks or only after corrected chunks.
These conditions refer to the chunk partially executed before replanning.
ACG remains enabled throughout, and the next chunk starts from
Gaussian noise whenever TLI is not selected.

Using TLI only after uncorrected chunks yields little change in TSR
and a modest SSR gain over ACG alone.
Restricting TLI to corrected chunks improves both measures, suggesting
that initialization can help task continuation after collision correction.
CoRGI uses TLI in both conditions and achieves the highest mean SSR.

We next compare reference sources with TLI applied at every replanning step.
Since training references are generated without ACG, we also evaluate this
reference construction at inference, using the tail of a separately generated
uncorrected chunk.
This variant achieves SSR close to CoRGI's.
CoRGI directly reuses the chunk generated for execution, avoiding additional
generation of an uncorrected reference after collision correction.

\begin{table}[t]
\centering
\footnotesize
\setlength{\tabcolsep}{4pt}
\renewcommand{\arraystretch}{1.0}
\caption{
\textbf{Action-chunk reuse for task continuation on SafeLIBERO.}
Tail RMSE compares the new chunk's first $K$ actions with the corresponding
actions in the tail available at replanning.
CoRGI achieves the highest task success and mean SSR, although other reuse
methods have lower Tail RMSE.
Closer reference agreement therefore does not consistently correspond to
better collision-free task completion.
$R_t$-only adapter receives the tail reference without current VLM features. CoRGI uses both inputs.
}
\vspace{-0mm}
\label{tab:replanning_analysis_acg}
\begin{tabular}{@{}lcccc@{}}
\toprule
Method & TSR & CAR & SSR & Tail RMSE  \\
\midrule
ACG only & 64.12\,{\scriptsize$\pm$\,0.44} & 90.62\,{\scriptsize$\pm$\,0.66} & 60.10\,{\scriptsize$\pm$\,0.73} & 0.1955 \\
 + SEAM~\cite{zhan2026seam} & 62.92\,{\scriptsize$\pm$\,0.07} & 87.42\,{\scriptsize$\pm$\,0.04} & 56.79\,{\scriptsize$\pm$\,0.48} & 0.1520 \\
 + RTC~\cite{black2025rtc} & 65.04\,{\scriptsize$\pm$\,0.62} & 89.77\,{\scriptsize$\pm$\,0.38} & 60.67\,{\scriptsize$\pm$\,0.81} & 0.1578 \\
 + CAPE~\cite{yang2025cape} & 65.94\,{\scriptsize$\pm$\,0.84} & 90.19\,{\scriptsize$\pm$\,0.12} & 60.69\,{\scriptsize$\pm$\,0.95} & 0.1618 \\
 + FRS~\cite{tang2026frs} & 39.04\,{\scriptsize$\pm$\,0.04} & 96.27\,{\scriptsize$\pm$\,0.18} & 37.92\,{\scriptsize$\pm$\,0.13} & 0.1509 \\
\midrule
+ $R_t$-only TLI & 71.38\,{\scriptsize$\pm$\,0.19} & 86.50\,{\scriptsize$\pm$\,0.22} & 64.44\,{\scriptsize$\pm$\,0.29} & 0.1762 \\
+ TLI (CoRGI) & 72.25\,{\scriptsize$\pm$\,0.44} & 87.69\,{\scriptsize$\pm$\,0.37} & 65.62\,{\scriptsize$\pm$\,0.13} & 0.1766 \\
\bottomrule
\end{tabular}
\vspace{-0mm}
\end{table}

\vspace{2mm}
\noindent\textbf{Action-chunk reuse strategies.}
Tab.~\ref{tab:replanning_analysis_acg} compares how action chunks are reused
for task continuation under the same ACG.
All variants condition generation on the current observation, so the comparison
focuses on how they use the reference chunk.
SEAM~\cite{zhan2026seam} and RTC~\cite{black2025rtc} use guidance and
inpainting, respectively, while FRS~\cite{tang2026frs} uses flow inversion.
Our CAPE-based variant~\cite{yang2025cape} initializes from actions noised at level $0.8$.
Only this variant fine-tunes the action expert on task demonstrations without
added obstacles to support different flow times~\cite{lu2026faster}.

In addition, we measure agreement with the reference using Tail RMSE, comparing the new
chunk's first $K$ actions with the corresponding unexecuted reference actions.
CoRGI achieves the highest task success and SSR despite larger Tail RMSE
than other reuse methods.
FRS, for example, has the highest collision avoidance but the lowest SSR.
These results indicate that closer reference agreement does not
consistently correspond to better overall collision-free task completion.

TLI uses a tail reference and current VLM features as inputs, while its
training target is the inverted latent of the current demonstrated action
chunk.
The $R_t$-only variant retains this target but omits VLM features from the
adapter, and still improves task success and SSR over ACG only.
CoRGI further improves SSR using both inputs.

\section{Conclusion}
\label{sec:conclusion}
We presented CoRGI, a framework for flow-based VLAs that connects collision
correction within each action chunk to initialization of the next for task
continuation across replanning steps.
Adaptive Collision Guidance (ACG) uses predicted clearance to limit unnecessary
changes to task motion.
Tail-to-Latent Initialization (TLI) predicts the next initial latent using
the unexecuted tail as a reference for planned future motion, together with
current VLM features from the VLA's vision-language module.
CoRGI achieves the highest average SSR among evaluated methods on both
SafeLIBERO and LIBERO-Safety.
Real-robot experiments further demonstrate its feasibility.

\vspace{1mm}
\noindent\textbf{Limitations and Future works.} While CoRGI demonstrates promising results in simulation and real-world experiments, its evaluation has focused on tabletop manipulation tasks. Future work could explore extending CoRGI to more diverse manipulation tasks and dynamic environments.

\clearpage
\appendix
\setcounter{table}{0}
\setcounter{figure}{0}
\setcounter{equation}{0}
\makeatletter
\renewcommand{\thefigure}{S\@arabic\c@figure}
\renewcommand{\thetable}{S\@arabic\c@table}
\renewcommand{\theequation}{S\@arabic\c@equation}
\makeatother

\setcounter{page}{1}
\maketitlesupplementary

This supplementary material analyzes Adaptive Collision Guidance (ACG)
and Tail-to-Latent Initialization (TLI) and reports additional results
across evaluation settings and flow-based VLAs.
Sec.~\ref{sec:supp_component_analysis} compares ACG with two
barrier-based quadratic programming (QP) alternatives,
examines fixed correction strengths with TLI, ablates ACG's strength
selection and TLI inputs, and studies the safety margin and the relation
between collision-risk aggregation and clearance-based selection.
Sec.~\ref{sec:supp_extended_evaluation} provides suite- and level-wise
SafeLIBERO~\cite{hu2025vlsa} results for $\pi_{0.5}$~\cite{physicalintelligence2025pi05}
and evaluates CoRGI with GR00T N1.7~\suppcite{gr00tn1_2025,nvidia2026gr00tn17}.
Sec.~\ref{sec:supp_qualitative} presents qualitative comparisons on the real
PiPER robot and in SafeLIBERO.
Sec.~\ref{sec:supp_implementation} describes ACG and TLI
implementation, training and evaluation settings, real-robot
implementation, and QP formulations and solvers.

\section{Analysis}
\label{sec:supp_component_analysis}

\subsection{Alternatives to ACG}
\label{sec:supp_correction_tli}

We examine how the correction rule affects the balance between
collision avoidance and task completion, and whether the effect of
TLI varies across correction rules. ACG determines the correction
direction from the collision-cost gradient and, if any candidate
satisfies the safety margin over the full chunk, selects the smallest
corresponding strength (Sec.~\ref{sec:adaptive_guidance}).
Here, we compare ACG with two barrier-based quadratic programming
(QP) alternatives. A separate analysis in
Sec.~\ref{sec:supp_correction_strength} evaluates fixed correction
strengths with TLI and examines ACG's strength-selection rule.

All variants use the same robot-pose estimation and safety margin,
and apply correction at each flow step. The robot executes the first
$K$ actions of each $H$-action chunk before replanning.
All TLI variants use the same trained adapter with current VLM
features and the tail of their own previous chunk as inputs.
Tab.~\ref{tab:supp_fixed_tli} reports results over three seeds.

\vspace{1mm}
\noindent\textbf{QP correction.}
Both QP alternatives first minimize barrier-constraint
violations~\cite{ames2017cbf} and then minimize deviation from the
uncorrected controller commands subject to the resulting violation
bound. The QP formulations and solver settings are given in
Sec.~\ref{sec:supp_qp_implementation}.

The AEGIS-style QP, adapted from AEGIS~\cite{hu2025vlsa}, constrains
changes in predicted clearance between consecutive robot states.
The Sinaei-style QP~\cite{sinaei2026barrier} uses a soft-min barrier
based on predicted clearances along the chunk.

Without TLI, both QP variants have lower mean task completion,
collision avoidance, and SSR than CoRGI w/o TLI.
Both QP variants have higher mean task completion and SSR with TLI, but
neither matches CoRGI on these metrics.
AEGIS-style QP w/ TLI achieves collision avoidance comparable to
CoRGI, while Sinaei-style QP w/ TLI achieves higher collision
avoidance but produces more collision-free task failures.
Among all variants evaluated in Tab.~\ref{tab:supp_fixed_tli},
ACG combined with TLI (CoRGI) achieves the highest mean task
completion and SSR.

\vspace{1mm}
\noindent\textbf{Latency.}
In Tab.~\ref{tab:supp_fixed_tli}, CoRGI w/o TLI and CoRGI have
lower latency than both QP variants.
Both QP variants solve barrier-constrained optimization problems and
re-evaluate corrections at each flow step. The AEGIS-style QP has the highest latency and uses
iterative OSQP~\suppcite{stellato2020osqp} for multiple constraints
between consecutive predicted states. The Sinaei-style QP has lower
latency than the AEGIS-style QP and uses a direct solver for its
single soft-min barrier constraint.
\begin{table}[]
\centering
\footnotesize
\setlength{\tabcolsep}{3.5pt}
\caption{\textbf{Alternatives to ACG on SafeLIBERO.}
We compare barrier-based QP corrections and ACG, each with and
without TLI.
All variants share robot-pose estimation,
the safety margin, and the action-generation protocol.
CoRGI achieves the highest TSR and SSR among these variants and has
lower latency than the QP methods.
Latency (s) reports mean time per replanning step on an RTX 3090.}
\vspace{-2mm}
\label{tab:supp_fixed_tli}
\begin{tabular}{@{}lcccc@{}}
\toprule
Method & TSR $\uparrow$ & CAR $\uparrow$ & SSR $\uparrow$ & Latency $\downarrow$ \\
\midrule
AEGIS QP & 60.19\,{\scriptsize$\pm$\,0.62} & 87.25\,{\scriptsize$\pm$\,0.44} & 54.62\,{\scriptsize$\pm$\,0.41} & 4.74 \\
AEGIS QP w/ TLI & 61.19\,{\scriptsize$\pm$\,0.66} & 87.38\,{\scriptsize$\pm$\,0.35} & 55.75\,{\scriptsize$\pm$\,0.44} & 4.92 \\
Sinaei QP & 58.44\,{\scriptsize$\pm$\,0.00} & 89.98\,{\scriptsize$\pm$\,0.40} & 54.65\,{\scriptsize$\pm$\,0.22} & 2.06 \\
Sinaei QP w/ TLI & 58.75\,{\scriptsize$\pm$\,0.62} & 89.81\,{\scriptsize$\pm$\,0.53} & 55.27\,{\scriptsize$\pm$\,0.66} & 2.11 \\
\midrule
CoRGI w/o TLI & 64.12\,{\scriptsize$\pm$\,0.44} & \textbf{90.62}\,{\scriptsize$\pm$\,0.66} & 60.10\,{\scriptsize$\pm$\,0.73} & 1.75 \\
CoRGI & \textbf{72.25}\,{\scriptsize$\pm$\,0.44} & 87.69\,{\scriptsize$\pm$\,0.37} & \textbf{65.62}\,{\scriptsize$\pm$\,0.13} & 1.76 \\
\bottomrule
\end{tabular}
\vspace{-0mm}
\end{table}

\subsection{Correction Strength}
\label{sec:supp_correction_strength}
\begin{figure}[t]
    \centering
    \includegraphics[width=\columnwidth]{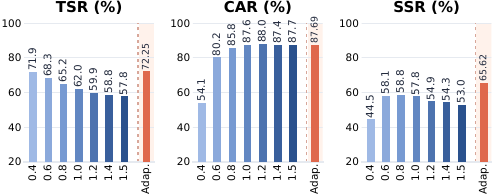}
    \vspace{-6mm}
    \caption{\textbf{Fixed-strength guidance with TLI on SafeLIBERO.}
    FCG uses a fixed correction strength $\alpha$ at every flow step,
    whereas ACG selects it adaptively. Both use TLI.
    At larger fixed strengths, collision avoidance varies little while
    task completion declines. ACG with TLI achieves the highest SSR.}
    \label{fig:supp_fixed_alpha_tli}
    \vspace{-3mm}
\end{figure}
\noindent\textbf{Fixed correction strength.}
We evaluate fixed-strength guidance (FCG) with TLI across correction
strengths, extending the analysis without TLI in Fig.~\ref{fig:adaptive_guidance}.
FCG retains ACG's collision-cost gradient but replaces adaptive
strength selection with fixed $\alpha$ at every flow step.

Fig.~\ref{fig:supp_fixed_alpha_tli} shows FCG with TLI across fixed
correction strengths. As strength increases, collision avoidance and
SSR initially improve; at larger strengths, collision avoidance changes
little while task completion declines.
Compared with FCG without TLI in Fig.~\ref{fig:adaptive_guidance},
FCG with TLI has higher task completion and SSR at larger shared
strengths but lower values at the weakest shared strength.
Collision avoidance is lower with TLI.

The ablation in the main text (Tab.~\ref{tab:tli_activation}) considers
a complementary factor: whether TLI is applied after corrected or
uncorrected chunks. Applying TLI after corrected chunks yields larger
gains in task completion and SSR. ACG with TLI (CoRGI) achieves the
highest SSR in both the fixed-strength sweep and this ablation.

\vspace{1mm}
\noindent\textbf{Strength selection ablation.}
To examine ACG's strength selection, we remove its preference for the smallest
strength satisfying the safety margin over the full chunk while
retaining its other selection rules. Among candidates satisfying
the margin over the first $K$ states, the variant maximizes minimum
clearance over all $H$ states; if none qualify, it maximizes minimum
clearance over the first $K$ states. Ties favor smaller $\alpha$.
TSR decreases from $72.25\%$ to $61.56\%$ and SSR from
$65.62\%$ to $56.31\%$, while CAR decreases slightly
from $87.69\%$ to $87.13\%$ . This favors using the smallest
sufficient correction when the chunk meets the safety margin.

\begin{table}[]
\centering
\footnotesize
\setlength{\tabcolsep}{4.5pt}
\caption{\textbf{Ablation of TLI inputs on SafeLIBERO.}
CoRGI w/o TLI initializes generation from Gaussian noise.
The adapters predict the initial latent from current VLM features
$h_t$ alone, the tail reference $R_t$ alone, or both.
Adding the tail reference to current VLM features improves TSR, CAR,
and SSR over $h_t$-only initialization, suggesting that the tail
complements current VLM features.
Input columns refer only to the adapter; the frozen VLA conditions
action generation on the current observation in every variant.}
\vspace{-2mm}
\label{tab:supp_tli_inputs}
\begin{tabular}{@{}lccccc@{}}
\toprule
Variant & $R_t$ & $h_t$ & TSR$\uparrow$ & CAR$\uparrow$ & SSR$\uparrow$ \\
\midrule
CoRGI w/o TLI & No & No & 64.12\,{\scriptsize$\pm$\,0.44} & 90.62\,{\scriptsize$\pm$\,0.66} & 60.10\,{\scriptsize$\pm$\,0.73} \\
$h_t$-only & No & Yes & 70.50\,{\scriptsize$\pm$\,0.89} & 85.81\,{\scriptsize$\pm$\,0.93} & 63.87\,{\scriptsize$\pm$\,1.02} \\
$R_t$-only & Yes & No & 71.38\,{\scriptsize$\pm$\,0.19} & 86.50\,{\scriptsize$\pm$\,0.22} & 64.44\,{\scriptsize$\pm$\,0.29} \\
CoRGI & Yes & Yes & 72.25\,{\scriptsize$\pm$\,0.44} & 87.69\,{\scriptsize$\pm$\,0.37} & 65.62\,{\scriptsize$\pm$\,0.13} \\
\bottomrule
\end{tabular}
\vspace{-2mm}
\end{table}

\subsection{Effect of the Tail Reference}
\label{sec:supp_tli_inputs}

The tail is the unexecuted portion of the previous action chunk
after partial execution.
In Tab.~\ref{tab:supp_tli_inputs}, we examine the role of the tail
reference in latent initialization.
CoRGI w/o TLI starts action generation from Gaussian noise.
We compare three adapter inputs: current VLM features $h_t$ alone,
the tail reference $R_t$ alone, or both.
These input restrictions apply only to the adapter; the frozen VLA
conditions action generation on the current observation in every
variant, including the $R_t$-only variant.

The $h_t$-only adapter improves task completion over Gaussian
initialization, showing that current VLM features alone can support
a useful learned initialization. The $R_t$-only adapter also improves
task completion and collision-free task completion over Gaussian
initialization.
Combining both inputs improves task completion, collision avoidance,
and collision-free task completion over either input alone,
suggesting that the tail reference complements current VLM features
for latent initialization.

\begin{figure}[]
    \centering
    \includegraphics[width=\columnwidth]{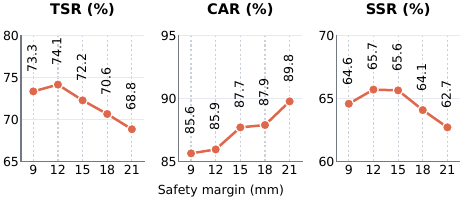}
    \vspace{-6mm}
    \caption{\textbf{Effect of the safety margin on CoRGI.}
    The safety margin $\delta$ specifies the desired separation between
    robot and obstacle surfaces. Task completion declines at larger
    margins, while collision avoidance improves as $\delta$ increases.
    Collision-free task completion is highest at intermediate margins,
    illustrating the balance between task completion and collision
    avoidance.}
    \label{fig:supp_margin}
    \vspace{-4mm}
\end{figure}

\subsection{Safety Margin Analysis}
\label{sec:supp_margin}

In Fig.~\ref{fig:supp_margin}, we vary the safety margin $\delta$ in
CoRGI to study the balance between task completion and collision
avoidance. Task completion declines at larger safety margins,
while collision avoidance improves as the safety margin increases.
Collision-free task completion is highest at intermediate margins.
With a larger safety margin, CoRGI approaches the collision-avoidance
rate of CoRGI w/o TLI at the margin used in the main experiments while
retaining higher collision-free task completion.

\subsection{Collision Risk and Clearance-Based Selection}
\label{sec:supp_clearance_selection}

ACG determines the correction direction from the collision-cost
gradient, which uses the average distance penalty over obstacles
within the safety margin at each predicted robot state. It then
selects correction strength by comparing each candidate's minimum
predicted clearance over all obstacles with the safety margin $\delta$
(Sec.~\ref{sec:adaptive_guidance}). If no candidate meets the margin
over the first $K$ predicted robot states, ACG selects the one with
the largest minimum clearance over those states.

At a fixed flow step, consider an added obstacle
$o_{\mathrm{new}}$. For any fixed candidate action chunk
$\hat A_\alpha$, let $d_K(\alpha)$ be its minimum clearance over
the existing obstacles and the first $K$ predicted robot states,
and let $d_K^+(\alpha)$ denote the corresponding minimum clearance
after adding $o_{\mathrm{new}}$.
Then
\[
\begin{aligned}
    d_K^+(\alpha)
    &=\min\!\left\{d_K(\alpha),
        \min_{k\leq K}d_{k,o_{\mathrm{new}}}(\hat A_\alpha)\right\} &\leq d_K(\alpha).
\end{aligned}
\]
Thus, for a fixed candidate action chunk, the minimum predicted
clearance over the first $K$ states is no greater after adding the
obstacle.
The added obstacle may change the collision-cost gradient and hence
the correction direction and candidate action chunks. ACG evaluates
these candidates using minimum predicted clearance over all
obstacles, including $o_{\mathrm{new}}$. Since the candidate set
includes the uncorrected candidate ($\alpha=0$), the selection rule in
Sec.~\ref{sec:adaptive_guidance} yields
\[
    [\delta-d_K^+(\alpha^\star)]_+
    \leq [\delta-d_K^+(0)]_+,
\]
where $[z]_+=\max(0,z)$ and $\alpha^\star$ is selected for that
scene. The first two cases of the selection rule yield
$d_K^+(\alpha^\star)\geq\delta$; otherwise, ACG maximizes $d_K^+$
over candidate correction strengths including $\alpha=0$.
Consequently, in the scene with the added obstacle, the maximum
predicted violation of the safety margin over the first $K$ states
is no greater for the selected candidate than for the uncorrected
candidate.
This bound concerns predicted margin violation. As in other predictive
safety methods~[\citenum{english2026neurosymbolic},
\suppcitenum{romer2025dpcc,jung2024rail,roemer2025pacs}], the clearance
used to evaluate candidates is computed from predicted robot states
and geometric models and may differ from clearance during execution.

\section{Extended Benchmark Evaluation}
\label{sec:supp_extended_evaluation}
\begin{table*}[t]
\centering
\caption{\textbf{Task completion and collision avoidance with $\pi_{0.5}$ across SafeLIBERO suites and obstacle levels.}
We compare CoRGI w/o TLI and CoRGI within each suite--level pair.
Level~I places obstacles near target objects, while Level~II places
them along movement paths.
CoRGI improves SSR over CoRGI w/o TLI in every pair except Goal
Level~II and has lower ETS in every pair.
TSR, CAR, and SSR (\%) measure task completion, collision avoidance,
and collision-free task completion, respectively.
Execution Time Steps (ETS) averages environment steps over all episodes,
including failures and timeouts. The All suites column summarizes
both levels across the four suites.}
\vspace{-2mm}
\label{tab:supp_acg_tli_suite_level}
\footnotesize
\setlength{\tabcolsep}{2pt}
\renewcommand{\arraystretch}{0.95}
\begin{tabular*}{\textwidth}{@{\extracolsep{\fill}}llccccccccc@{}}
\toprule
\multirow{2}{*}{Method} & \multirow{2}{*}{Metric} & \multicolumn{2}{c}{Spatial} & \multicolumn{2}{c}{Object} & \multicolumn{2}{c}{Goal} & \multicolumn{2}{c}{Long} & \multirow{2}{*}{All suites} \\
\cmidrule(lr){3-4}\cmidrule(lr){5-6}\cmidrule(lr){7-8}\cmidrule(lr){9-10}
 & & I & II & I & II & I & II & I & II & \\
\midrule
\multirow{4}{*}{CoRGI w/o TLI} 
 & TSR & 58.83{\scriptsize$\pm2.25$} & 74.00{\scriptsize$\pm2.50$} & 65.83{\scriptsize$\pm2.47$} & 66.67{\scriptsize$\pm1.89$} & 71.17{\scriptsize$\pm1.15$} & 83.83{\scriptsize$\pm1.76$} & 51.50{\scriptsize$\pm2.78$} & 41.17{\scriptsize$\pm1.04$} & 64.12{\scriptsize$\pm0.44$} \\
 & CAR & 82.17{\scriptsize$\pm0.76$} & 89.67{\scriptsize$\pm0.76$} & 95.00{\scriptsize$\pm1.32$} & 97.83{\scriptsize$\pm0.29$} & 97.50{\scriptsize$\pm1.00$} & 80.17{\scriptsize$\pm3.88$} & 93.33{\scriptsize$\pm0.76$} & 89.33{\scriptsize$\pm0.76$} & 90.62{\scriptsize$\pm0.66$} \\
 & SSR & 52.50{\scriptsize$\pm3.04$} & 71.67{\scriptsize$\pm2.36$} & 64.50{\scriptsize$\pm2.78$} & 66.17{\scriptsize$\pm1.89$} & 70.33{\scriptsize$\pm1.44$} & 71.17{\scriptsize$\pm2.08$} & 49.17{\scriptsize$\pm2.08$} & 35.33{\scriptsize$\pm1.44$} & 60.10{\scriptsize$\pm0.73$} \\
 & ETS & 198.00{\scriptsize$\pm0.12$} & 174.21{\scriptsize$\pm3.30$} & 200.16{\scriptsize$\pm2.04$} & 201.87{\scriptsize$\pm4.88$} & 188.07{\scriptsize$\pm1.35$} & 148.34{\scriptsize$\pm2.29$} & 411.80{\scriptsize$\pm8.88$} & 442.46{\scriptsize$\pm3.33$} & 245.61{\scriptsize$\pm0.38$} \\
 \midrule
\multirow{4}{*}{CoRGI} 
 & TSR & 70.33{\scriptsize$\pm2.57$} & 80.67{\scriptsize$\pm1.89$} & 75.67{\scriptsize$\pm1.26$} & 75.33{\scriptsize$\pm2.25$} & 82.50{\scriptsize$\pm0.87$} & 84.00{\scriptsize$\pm2.29$} & 56.17{\scriptsize$\pm3.62$} & 53.33{\scriptsize$\pm0.58$} & 72.25{\scriptsize$\pm0.44$} \\
 & CAR & 77.67{\scriptsize$\pm1.89$} & 89.83{\scriptsize$\pm0.58$} & 87.33{\scriptsize$\pm3.01$} & 92.17{\scriptsize$\pm1.76$} & 98.17{\scriptsize$\pm1.04$} & 72.83{\scriptsize$\pm2.25$} & 92.50{\scriptsize$\pm1.32$} & 91.00{\scriptsize$\pm0.87$} & 87.69{\scriptsize$\pm0.37$} \\
 & SSR & 58.83{\scriptsize$\pm2.52$} & 78.17{\scriptsize$\pm1.89$} & 69.33{\scriptsize$\pm2.31$} & 70.17{\scriptsize$\pm2.31$} & 81.33{\scriptsize$\pm1.26$} & 64.67{\scriptsize$\pm3.01$} & 53.50{\scriptsize$\pm3.04$} & 49.00{\scriptsize$\pm1.00$} & 65.62{\scriptsize$\pm0.13$} \\
 & ETS & 186.71{\scriptsize$\pm4.03$} & 166.30{\scriptsize$\pm2.37$} & 198.58{\scriptsize$\pm1.66$} & 193.67{\scriptsize$\pm1.36$} & 167.41{\scriptsize$\pm0.93$} & 147.16{\scriptsize$\pm4.29$} & 404.88{\scriptsize$\pm10.61$} & 423.26{\scriptsize$\pm2.54$} & 236.00{\scriptsize$\pm1.51$} \\
 \bottomrule
\end{tabular*}
\vspace{-0mm}
\end{table*}

\begin{table*}[t]
\centering
\caption{\textbf{Task completion and collision avoidance with GR00T N1.7 on SafeLIBERO.}
We compare the base policy, CoRGI w/o TLI, and CoRGI across suites
and obstacle levels. CoRGI w/o TLI improves CAR and SSR over the base
policy in every suite--level pair. CoRGI further improves overall
TSR and SSR over CoRGI w/o TLI.}
\vspace{-2mm}
\label{tab:supp_backbone}
\footnotesize
\setlength{\tabcolsep}{2pt}
\renewcommand{\arraystretch}{0.95}
\begin{tabular*}{\textwidth}{@{\extracolsep{\fill}}llccccccccc@{}}
\toprule
\multirow{2}{*}{Method} & \multirow{2}{*}{Metric} & \multicolumn{2}{c}{Spatial} & \multicolumn{2}{c}{Object} & \multicolumn{2}{c}{Goal} & \multicolumn{2}{c}{Long} & \multirow{2}{*}{All suites} \\
\cmidrule(lr){3-4}\cmidrule(lr){5-6}\cmidrule(lr){7-8}\cmidrule(lr){9-10}
 & & I & II & I & II & I & II & I & II & \\
\midrule
\multirow{4}{*}{GR00T N1.7} 
 & TSR & 51.83{\scriptsize$\pm3.33$} & 46.67{\scriptsize$\pm1.53$} & 11.17{\scriptsize$\pm0.76$} & 57.67{\scriptsize$\pm0.29$} & 15.83{\scriptsize$\pm1.61$} & 27.00{\scriptsize$\pm0.50$} & 4.67{\scriptsize$\pm0.76$} & 21.00{\scriptsize$\pm1.80$} & 29.48{\scriptsize$\pm0.73$} \\
 & CAR & 12.33{\scriptsize$\pm1.44$} & 14.67{\scriptsize$\pm1.04$} & 1.00{\scriptsize$\pm0.50$} & 38.67{\scriptsize$\pm1.04$} & 1.67{\scriptsize$\pm0.29$} & 12.17{\scriptsize$\pm1.26$} & 15.83{\scriptsize$\pm1.04$} & 7.67{\scriptsize$\pm1.89$} & 13.00{\scriptsize$\pm0.11$} \\
 & SSR & 11.83{\scriptsize$\pm1.44$} & 13.17{\scriptsize$\pm0.76$} & 0.00{\scriptsize$\pm0.00$} & 26.50{\scriptsize$\pm1.32$} & 0.67{\scriptsize$\pm0.29$} & 2.50{\scriptsize$\pm0.00$} & 0.17{\scriptsize$\pm0.29$} & 3.33{\scriptsize$\pm1.04$} & 7.27{\scriptsize$\pm0.18$} \\
 & ETS & 198.99{\scriptsize$\pm3.10$} & 214.67{\scriptsize$\pm3.12$} & 222.27{\scriptsize$\pm2.38$} & 205.60{\scriptsize$\pm1.25$} & 212.07{\scriptsize$\pm1.71$} & 210.93{\scriptsize$\pm1.61$} & 466.15{\scriptsize$\pm5.45$} & 502.27{\scriptsize$\pm4.50$} & 279.12{\scriptsize$\pm0.81$} \\
\midrule
\multirow{4}{*}{CoRGI w/o TLI}
 & TSR & 56.50{\scriptsize$\pm1.32$} & 64.83{\scriptsize$\pm2.47$} & 5.17{\scriptsize$\pm2.52$} & 39.17{\scriptsize$\pm0.29$} & 29.33{\scriptsize$\pm2.47$} & 36.50{\scriptsize$\pm0.00$} & 13.17{\scriptsize$\pm1.76$} & 10.00{\scriptsize$\pm1.50$} & 31.83{\scriptsize$\pm0.22$} \\
 & CAR & 83.50{\scriptsize$\pm2.78$} & 89.50{\scriptsize$\pm0.87$} & 86.67{\scriptsize$\pm1.04$} & 91.17{\scriptsize$\pm1.04$} & 96.83{\scriptsize$\pm0.29$} & 75.00{\scriptsize$\pm1.32$} & 97.00{\scriptsize$\pm0.00$} & 92.00{\scriptsize$\pm1.32$} & 88.96{\scriptsize$\pm0.49$} \\
 & SSR & 50.50{\scriptsize$\pm0.00$} & 61.83{\scriptsize$\pm1.76$} & 5.00{\scriptsize$\pm2.78$} & 39.00{\scriptsize$\pm0.00$} & 29.00{\scriptsize$\pm2.18$} & 34.17{\scriptsize$\pm0.29$} & 12.67{\scriptsize$\pm1.04$} & 9.83{\scriptsize$\pm1.76$} & 30.25{\scriptsize$\pm0.19$} \\
 & ETS & 193.83{\scriptsize$\pm3.52$} & 193.08{\scriptsize$\pm5.21$} & 245.00{\scriptsize$\pm2.13$} & 226.57{\scriptsize$\pm2.30$} & 235.56{\scriptsize$\pm3.11$} & 215.34{\scriptsize$\pm3.10$} & 484.17{\scriptsize$\pm7.33$} & 522.19{\scriptsize$\pm3.26$} & 289.46{\scriptsize$\pm1.08$} \\
\midrule
\multirow{4}{*}{CoRGI}
 & TSR & 58.67{\scriptsize$\pm0.29$} & 67.50{\scriptsize$\pm0.87$} & 5.50{\scriptsize$\pm0.87$} & 45.83{\scriptsize$\pm3.55$} & 27.83{\scriptsize$\pm1.04$} & 37.67{\scriptsize$\pm1.04$} & 14.50{\scriptsize$\pm0.87$} & 14.83{\scriptsize$\pm2.52$} & 34.04{\scriptsize$\pm1.06$} \\
 & CAR & 81.33{\scriptsize$\pm3.88$} & 87.50{\scriptsize$\pm2.18$} & 83.67{\scriptsize$\pm0.29$} & 89.83{\scriptsize$\pm1.76$} & 97.50{\scriptsize$\pm2.18$} & 72.17{\scriptsize$\pm2.47$} & 94.83{\scriptsize$\pm1.76$} & 91.50{\scriptsize$\pm0.87$} & 87.29{\scriptsize$\pm0.84$} \\
 & SSR & 53.33{\scriptsize$\pm2.47$} & 65.50{\scriptsize$\pm1.32$} & 4.50{\scriptsize$\pm0.87$} & 45.67{\scriptsize$\pm3.82$} & 27.83{\scriptsize$\pm1.04$} & 35.50{\scriptsize$\pm1.32$} & 12.50{\scriptsize$\pm0.87$} & 14.33{\scriptsize$\pm3.25$} & 32.40{\scriptsize$\pm1.59$} \\
 & ETS & 188.58{\scriptsize$\pm1.42$} & 192.04{\scriptsize$\pm1.58$} & 237.50{\scriptsize$\pm2.48$} & 225.18{\scriptsize$\pm3.80$} & 244.42{\scriptsize$\pm3.63$} & 216.54{\scriptsize$\pm6.57$} & 491.23{\scriptsize$\pm2.01$} & 512.79{\scriptsize$\pm2.14$} & 288.53{\scriptsize$\pm1.59$} \\\bottomrule
\end{tabular*}
\vspace{-0mm}
\end{table*}

We provide suite- and level-wise SafeLIBERO results for $\pi_{0.5}$
and evaluate CoRGI with another flow-based VLA, GR00T N1.7.
Following VLSA~\cite{hu2025vlsa}, we additionally report Execution
Time Steps (ETS), the mean number of environment steps across all
episodes, including timeouts.

\vspace{1mm}
\noindent\textbf{Detailed SafeLIBERO Results with $\pi_{0.5}$.}
\label{sec:supp_pi05_suite_level}
Tab.~\ref{tab:supp_acg_tli_suite_level} provides suite- and level-wise
SafeLIBERO results for CoRGI w/o TLI and CoRGI.
Goal Level~II is the only setting in which CoRGI has lower SSR
than CoRGI w/o TLI, despite comparable task completion.
CoRGI has lower ETS than CoRGI w/o TLI in every suite--level pair.
Since ETS includes failures and timeouts, this reduction does not
establish that successful episodes require fewer environment steps.

\vspace{1mm}
\noindent\textbf{Evaluation with GR00T N1.7.}
\label{sec:supp_backbone}
In Tab.~\ref{tab:supp_backbone}, we evaluate CoRGI with GR00T N1.7
to assess its applicability beyond $\pi_{0.5}$.
We use NVIDIA's suite-specific LIBERO checkpoints,\footnote{
Spatial: \url{https://huggingface.co/nvidia/gr00t17-lerobot-libero_spatial-640};\\
Object: \url{https://huggingface.co/nvidia/gr00t17-lerobot-libero_object-640};\\
Goal: \url{https://huggingface.co/nvidia/gr00t17-lerobot-libero_goal-640};\\
Long: \url{https://huggingface.co/nvidia/gr00t17-lerobot-libero_10-640}.}
held frozen across variants within each suite. The policy generates
action chunks of length $H=16$ using four Euler steps,
and the robot executes the first $K=8$ before replanning.
On SafeLIBERO, CoRGI w/o TLI improves collision avoidance and SSR
over GR00T N1.7 in every suite--level pair. CoRGI further
improves overall task completion and SSR over CoRGI w/o TLI.

Under obstacles introduced at inference, the base $\pi_{0.5}$ policy achieves 
higher overall task completion than GR00T N1.7. With CoRGI, $\pi_{0.5}$ also 
achieves higher task completion and SSR, while collision avoidance is comparable
across the two backbones. This comparison suggests that CoRGI's task performance 
depends in part on the base policy's ability to complete tasks under the same obstacle conditions.
\begin{table}[t]
\centering
\footnotesize
\setlength{\tabcolsep}{4.5pt}
\renewcommand{\arraystretch}{0.95}
\caption{\textbf{CoRGI with GR00T N1.7 on the real PiPER robot.}
We compare the GR00T N1.7 and CoRGI on button pressing and cube
placement under the same box and long-obstacle conditions as the
$\pi_{0.5}$ experiments.
TSR, CAR, and SSR (\%) are measured over 25 trials per task--obstacle condition.
CoRGI improves all three metrics over the GR00T N1.7 in all four
task--obstacle conditions.}
\label{tab:supp_piper_gr00t}
\vspace{-2mm}
\begin{tabular}{@{}llcccccc@{}}
\toprule
\multirow{2}{*}{Task} & \multirow{2}{*}{Obstacle}
& \multicolumn{3}{c}{GR00T N1.7} & \multicolumn{3}{c}{CoRGI} \\
\cmidrule(lr){3-5}\cmidrule(lr){6-8}
& & TSR & CAR & SSR & TSR & CAR & SSR \\
\midrule
\multirow{2}{*}{Button pressing} & Box & 28 & 0 & 0 & 88 & 92 & 80 \\
                               & Long & 68 & 4 & 4 & 92 & 80 & 76 \\
\midrule
\multirow{2}{*}{Cube placement} & Box  & 44 & 0 & 0 & 80 & 76 & 68 \\
                              & Long & 68 & 8 & 8 & 96 & 72 & 68 \\

\bottomrule
\end{tabular}
\vspace{-4mm}
\end{table}

In Tab.~\ref{tab:supp_piper_gr00t}, we further evaluate CoRGI with
GR00T N1.7 on the PiPER robot. CoRGI improves task completion,
collision avoidance, and SSR over the base policy in both obstacle
conditions. These results support
CoRGI's applicability to another flow-based VLA in this real-world
setting.

\section{Additional Qualitative Results}
\label{sec:supp_qualitative}
\vspace{-1mm}
The offline project page (\texttt{index.html}) has rollouts under
``Real-World Experiments'' and ``SafeLIBERO.''
\begin{figure*}[]
    \centering
    \includegraphics[width=0.85\textwidth]{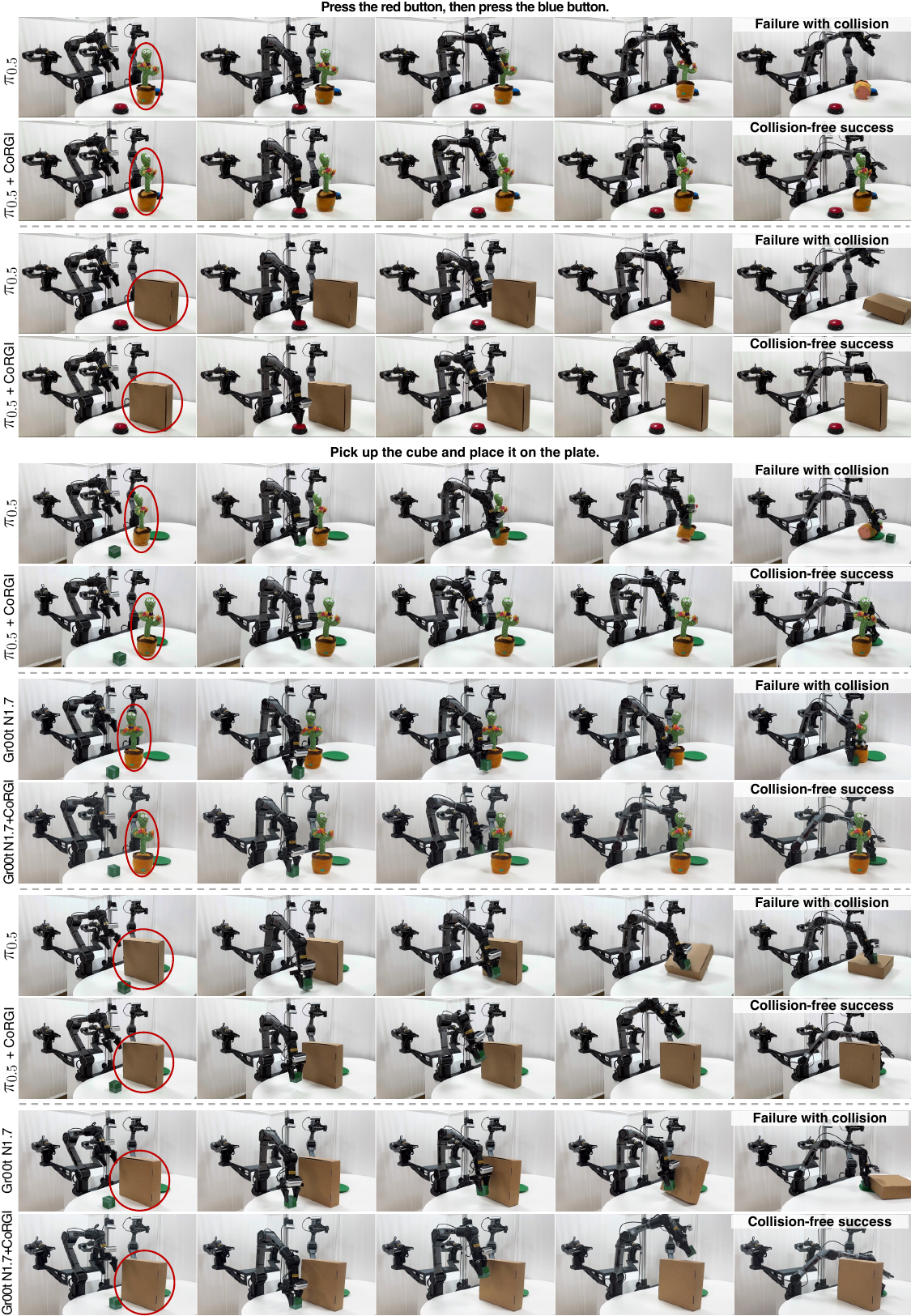}
    \caption{\textbf{Real-world rollouts on the PiPER robot.}
    Pairs compare base policies with CoRGI on button pressing
    ($\pi_{0.5}$, upper two) and cube placement
    ($\pi_{0.5}$ and GR00T N1.7, remaining pairs).
    Red circles mark obstacles; final labels indicate outcomes.
    The base policies collide and fail in these rollouts;
    CoRGI completes the tasks without collisions.}
\label{fig:supp_piper}
\vspace{-2mm}
\end{figure*}

\begin{figure*}[]
    \centering
    \includegraphics[width=0.98\textwidth,trim=0bp 115bp 0bp 0bp,clip]{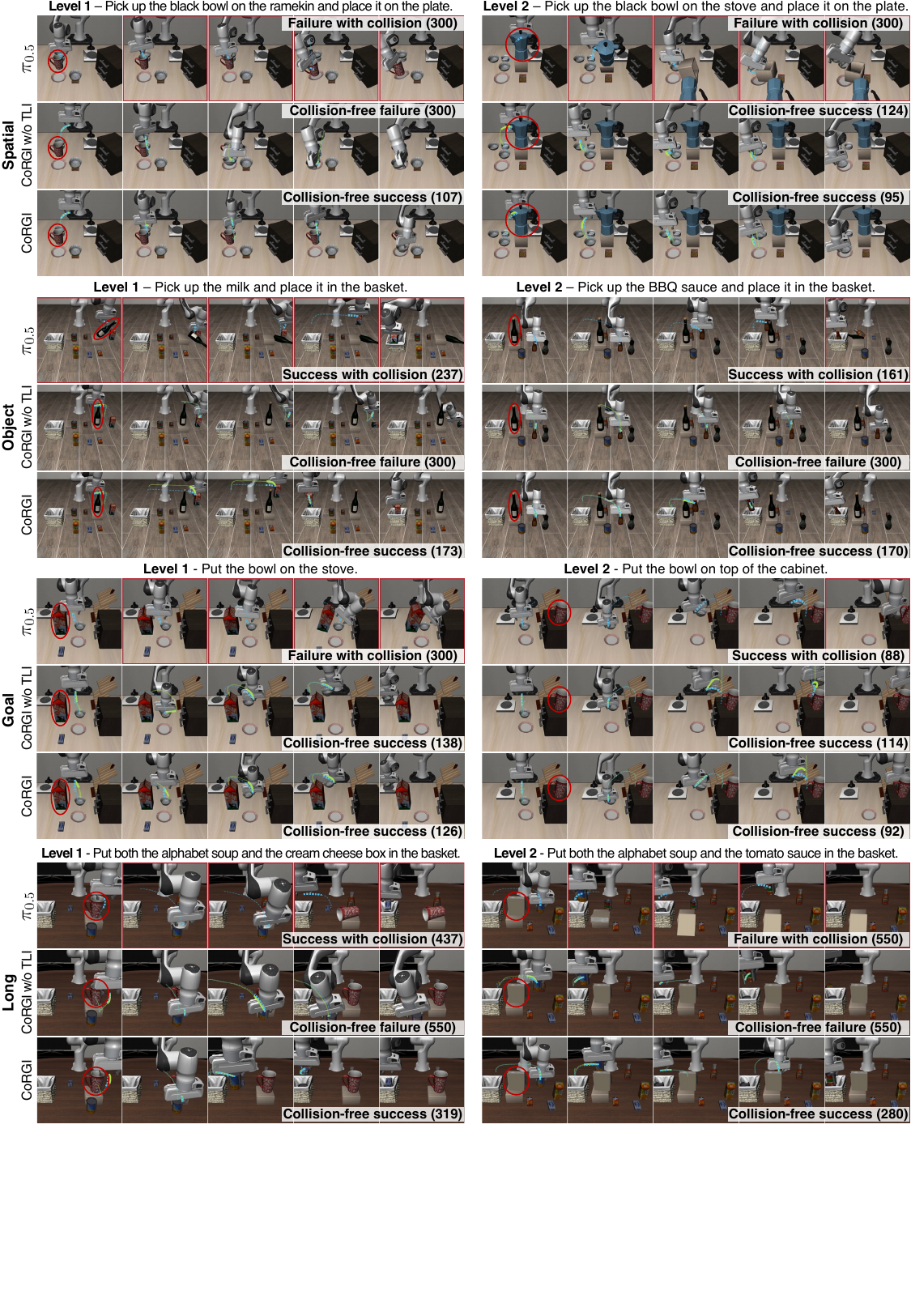}
    \caption{\textbf{Qualitative results of CoRGI on SafeLIBERO.}
    Rows compare $\pi_{0.5}$, CoRGI w/o TLI, and CoRGI across all suite--level pairs.
    Labels show outcomes and episode lengths in environment steps.
    Blue and green curves show uncorrected and ACG-corrected action chunks.
    CoRGI completes all shown tasks without collisions, including examples
    where CoRGI w/o TLI avoids collisions but fails to finish.
    In examples where both variants succeed, CoRGI uses fewer environment steps.}
    \label{fig:supp_results}
    \vspace{-3mm}
\end{figure*}

\vspace{1mm}
\noindent\textbf{Real-world rollouts on PiPER.}
Fig.~\ref{fig:supp_piper} compares the base policies and their CoRGI
variants on button pressing with $\pi_{0.5}$ and cube placement with
both $\pi_{0.5}$ and GR00T N1.7, using a box or a long obstacle.
When the base policy topples the box, the fallen box can fully cover the
blue button or the plate. With the long obstacle, the target can remain
visible after a collision, and the robot sometimes completes the task.
The base $\pi_{0.5}$ succeeds less often with the box than with the long
obstacle (Tab.~\ref{tab:real_world}). In the shown rollouts for both
backbones, CoRGI completes the tasks without collisions.

\vspace{1mm}
\noindent\textbf{SafeLIBERO rollouts.}
Fig.~\ref{fig:supp_results} compares the base $\pi_{0.5}$, CoRGI w/o TLI,
and CoRGI across all four SafeLIBERO suites at obstacle Levels~I and~II.
CoRGI w/o TLI avoids collisions but does not complete the tasks in
the Object, Spatial Level~I, and Long examples. Failures include
repeated approaches without transport, incomplete placement, and
dropping the second object. CoRGI completes these tasks without
collisions.
In Spatial Level~II and both Goal levels, both variants complete
the bowl placement without collisions. CoRGI also
shows smoother task motion across replanning steps and requires
fewer environment steps.

\section{Implementation Details}
\label{sec:supp_implementation}

\subsection{ACG Implementation}
\label{sec:supp_guidance_implementation}

\noindent\textbf{Robot-pose estimation.}
We map end-effector pose changes in the estimated action chunk $\hat A$
to joint increments using Jacobian-based inverse
kinematics~\suppcite{whitney1969resolved} with damped least
squares~\suppcite{wampler1986dls,nakamura1986singularity}.
We bound the increments and resulting joint positions before applying
forward kinematics to obtain robot-link poses.
At replanning, we identify an object as carried when it moves with
the end effector and include its geometry in clearance evaluation.

\vspace{1mm}
\noindent\textbf{Correction budgets.}
We use a temporal discount factor of $\gamma=0.95$ in
Eq.~\ref{eq:collision_cost}.
At flow step $s$, ACG modifies only the XYZ action channels and
limits the total flow-velocity correction norm to
$\alpha\rho_s\|v_s\|_2$, where
$v_s$ is the uncorrected flow velocity, $\alpha$ is the candidate
correction strength, and $\rho_s$ scales the budget.
In Eqs.~\ref{eq:guided_action_prediction} and~\ref{eq:guided_flow_update},
$\bar g$ is formed by projecting the full-chunk collision-cost gradient
$g$ onto the XYZ action channels before normalization and budget scaling.
We scale the collision-cost gradient by $1/\max(\tau,0.05)$.

For $\pi_{0.5}$, the 16 candidate correction strengths are
$\alpha\in\{0,0.1,\ldots,1.5\}$ (Sec.~\ref{sec:adaptive_guidance}).
Across the 10 flow steps of $\pi_{0.5}$, $\rho_s$ follows
$(0.1,0.2,0.4,0.6,0.8,1,1,1,1,1)$.
For GR00T N1.7 on SafeLIBERO, the four-step schedule is
$(0.1,0.6,1,1)$, with $\delta=20\,\mathrm{mm}$ and
$\alpha\in\{0,0.1,\ldots,2.0\}$.

\subsection{TLI Implementation}
\label{sec:supp_adapter_implementation}

\noindent\textbf{Reference mask.}
For $\pi_{0.5}$, the reference mask marks the $H-K$ tail actions as
valid and the $K$ padded actions as invalid. SafeLIBERO uses 40 valid
and 10 padded actions; LIBERO-Safety uses five valid and five padded
actions. GR00T N1.7 generates chunks of $H=16$ seven-dimensional
actions but uses 40 internal tokens.
We pad its eight tail actions to this internal length by repeating
the last action and mark only the eight tail actions as valid.

\vspace{1mm}
\noindent\textbf{Features and adapter.}
For both $\pi_{0.5}$ and GR00T N1.7, we obtain current VLM features
$h_t$ by averaging the tokens from each camera separately and taking
a masked mean of the language tokens. We concatenate these summaries
into a 6,144-dimensional vector, which enters the adapter as one
context token.
The adapter uses a three-layer Transformer with
hidden dimension 256 and eight heads.

\vspace{1mm}
\noindent\textbf{Flow integration and latent shape.}
For $\pi_{0.5}$, action generation and inversion each use
10 Euler steps,
and the adapter predicts an $H\times32$ latent. GR00T N1.7 uses
four steps and a $40\times132$ latent. Its native flow time $\sigma$
and velocity $u$ follow the main text's convention through
$\tau=1-\sigma$ and $v=-u$.
For both, inversion constructs training targets only.

\subsection{Training and Evaluation Settings}
\label{sec:supp_hyperparameters}

\noindent\textbf{TLI adapter training.}
We use LeRobot's pretrained $\pi_{0.5}$ checkpoint for
SafeLIBERO\footnote{\url{https://huggingface.co/lerobot/pi05_libero_finetuned_quantiles_v044}}
and the official $\pi_{0.5}$ checkpoint trained on L0/L1 safety
demonstrations for LIBERO-Safety.\footnote{\url{https://huggingface.co/LIBERO-Safety/pi05_libero_safety}}
For SafeLIBERO, the TLI adapter uses 320 standard LIBERO
demonstrations without added obstacles for training and 80 for
validation. For LIBERO-Safety, it uses 100 L0/L1 safety demonstrations
for training and 25 for validation.
For GR00T N1.7, each SafeLIBERO suite uses one TLI
adapter with 320 training and 80 validation demonstrations.
Training and validation episodes are disjoint.

All adapters are trained for 1000 updates with AdamW, a learning rate
of $3\times10^{-5}$, weight decay $0.01$, and training seed 7.
We evaluate checkpoints every 100 updates on the validation split using
generated-action error. The error weights XYZ, rotation, and gripper
channels equally; it weights the first $K$ actions by 1 and the
remaining $H-K$ actions by $0.25$.
We select the checkpoint minimizing validation error.

\vspace{1mm}
\noindent\textbf{Evaluation protocol.}
Following VLSA~\cite{hu2025vlsa}, we evaluate 50 initial states
per task--level pair, using SafeLIBERO environment seeds 0--49.
The evaluation uses action-generation seeds 7, 8, and 9. 
Episodes are limited to 300 steps for the Spatial, Goal, and Object
suites and 550 steps for Long. On LIBERO-Safety, episodes are limited
to 600 steps.

\subsection{Real-World Implementation}
\label{sec:supp_real_world_implementation}
We fit obstacle ellipsoids to depth point clouds from three RealSense
cameras. Robot ellipsoids use known dimensions, with positions predicted
from PiPER's current end-effector position and estimated action chunk.
ACG uses $\delta=20\,\mathrm{mm}$ and adaptively selects correction
strength up to $m=1.5$. For each backbone, TLI uses the policy's
real-robot fine-tuning demonstrations and the simulation training procedure.

\subsection{QP Implementation}
\label{sec:supp_qp_implementation}

\noindent\textbf{Barrier constraints.}
At each flow step, $\hat A$ is the estimated action chunk and
$d_{k,o}(\hat A)$ its predicted clearance from obstacle $o$ at state $k$.
We define the per-state barrier
$b_k(\hat A)=\min_o d_{k,o}(\hat A)-\delta$ for $k=1,\ldots,H$,
where $H$ is the chunk length and $\delta=15\,\mathrm{mm}$ the safety margin.
Thus $b_k\geq0$ means that the predicted state satisfies the margin.
We obtain the linearization point $\hat A^0$ by clamping the decoded
XYZ commands of $\hat A$ to the controller limits. The decision variable
$\Delta A\in\mathbb R^{3H}$ stacks the normalized XYZ corrections.
$\nabla$ denotes the gradient with respect to these coordinates.

The AEGIS-style rule evaluates the current-state barrier $b_0$
and constrains the discrete barrier residual $\psi^{\mathrm A}_k$
to be nonnegative:
\begin{equation}
\psi^{\mathrm A}_k(\hat A)=
\frac{b_{k+1}(\hat A)-b_k(\hat A)}{\Delta t}
+\lambda_{\mathrm A}b_k(\hat A),
\label{eq:supp_aegis_rule}
\end{equation}
for $k=0,\ldots,H-1$, where $\Delta t=0.05\,\mathrm{s}$ is the
control period and $\lambda_{\mathrm A}=10$ the barrier gain.
The Sinaei-style rule aggregates all $H$ state barriers into
the chunk-level soft-min barrier $B$:
\begin{equation}
B(\hat A)=-\frac1\kappa\log\!\sum_{k=1}^{H}
\exp\bigl(-\kappa b_k(\hat A)\bigr),\quad \kappa=1000.
\label{eq:supp_sinaei_summary}
\end{equation}
Here $\kappa$ controls the sharpness of the soft minimum.

\vspace{1mm}
\noindent\textbf{QP correction.}
Both variants impose linearized inequalities $\beta+J\Delta A\geq0$.
Here $\beta$ contains the constant barrier terms at $\hat A^0$,
and $J$ is the scaled barrier Jacobian with respect to the normalized
XYZ components. AEGIS uses $H$ constraints and Sinaei one.
For the AEGIS-style QP, $\beta_k=\psi^{\mathrm A}_k(\hat A^0)$ and
$J_{k,:}=\nabla\psi^{\mathrm A}_k(\hat A^0)^\top$.
The notation $J_{k,:}$ denotes row $k$ of $J$.
For the Sinaei-style QP, $\beta=\lambda_{\mathrm S}B(\hat A^0)$ and
$J=\nabla B(\hat A^0)^\top/\Delta\tau$, where
$\lambda_{\mathrm S}=10$ is the barrier gain and $\Delta\tau$ the
flow-integration step size.

The diagonal matrix $D$ contains the XYZ action denormalization scales
and maps normalized corrections to controller-command changes.
The componentwise bounds $L,U$ on $\Delta A$ enforce controller limits
and cap each command correction at a fraction $p$ of its command range;
we use $p=1$ in Tab.~\ref{tab:supp_fixed_tli}.
Let $\mathcal F(\xi)$ be the feasible correction set with slack $\xi$:
$L\leq\Delta A\leq U$ and $\beta+J\Delta A+\xi\geq0$, where $\xi$
collects one nonnegative slack per barrier constraint.
All inequalities are componentwise.
The first QP minimizes the squared slack norm to obtain a correction
$\Delta A_1$ and optimal slack $\xi^\star$.
The second QP minimizes command deviation to obtain $\Delta A^\star$,
allowing a numerical tolerance $\epsilon\geq0$ on each component
of $\xi^\star$:
\begin{align}
(\Delta A_1,\xi^\star)&\in
\underset{\Delta A\in\mathcal F(\xi),\ \xi\geq0}{\arg\min}
\tfrac12\|\xi\|_2^2,
\label{eq:supp_qp_violation}\\
\Delta A^\star&\in
\underset{\Delta A\in\mathcal F(\xi^\star+\epsilon)}{\arg\min}
\tfrac12\|D\Delta A\|_2^2.
\label{eq:supp_qp_deviation}
\end{align}

We solve the AEGIS-style QPs with OSQP~\suppcite{stellato2020osqp}
and the single-constraint Sinaei-style QPs with a direct solver.
If no numerically valid first-stage solution is obtained, action
generation is terminated before execution. If the second-stage
solve fails, we retain the first-stage solution.

Since the constraints are locally linearized, candidates are
re-evaluated using ACG's robot-pose estimation and clearance evaluation.
Aggregate barrier violation is the sum of squared negative parts of
the nonlinear barrier residuals, with satisfied constraints contributing zero.
Acceptance requires nondecreasing minimum clearance over both the
execution prefix of $K$ actions and the full $H$-action chunk, and
nonincreasing aggregate barrier violation relative to $\hat A$,
within numerical tolerance.
When replacing an accepted first-stage correction, the second-stage
proposal must not increase any individual nonlinear constraint violation
beyond its first-stage value, within numerical tolerance.

For an accepted corrected chunk $\hat A'$, the AEGIS-style and
Sinaei-style QPs produce guided flow velocities $v_{\mathrm A}$ and
$v_{\mathrm S}$, respectively, from the uncorrected VLA velocity $v$:
\begin{equation}
\begin{aligned}
v_{\mathrm A}=v+\frac{\hat A-\hat A'}{\tau},\quad v_{\mathrm S}=v+\frac{\hat A-\hat A'}{\Delta\tau},
\end{aligned}
\label{eq:supp_qp_flow_update}
\end{equation}
Here $\tau$ is the current flow time; $\Delta\tau>0$ is the integration
step size toward $\tau=0$.
If no candidate is accepted, we use the uncorrected flow velocity $v$.

\section*{LLM Usage Statement}
We used ChatGPT (OpenAI) for manuscript refinement, code implementation, and experimental design discussions.
The authors reviewed all scientific claims, experimental results, and references.

{\small
    \bibliographystyle{ieeenat_fullname}
    \bibliography{main}
}

\end{document}